%% file: main.tex
\documentclass[10pt,twocolumn,letterpaper]{article}

\usepackage{preprint}

\input{preamble}

\definecolor{linkblue}{rgb}{0.21,0.49,0.74}
\usepackage[pagebackref,breaklinks,colorlinks,allcolors=linkblue]{hyperref}

\title{Imagine a World with an Evolving Panoramic Memory}

\author{\large
  Sibo Wu\textsuperscript{1}\quad
  Binbin Huang\textsuperscript{2}\quad
  Shenhan Qian\textsuperscript{3}\quad
  Huachen Gao\textsuperscript{1}\quad
  Anpei Chen\textsuperscript{1}\\[8pt]
  \textsuperscript{1}Westlake University\quad
  \textsuperscript{2}The University of Hong Kong\quad
  \textsuperscript{3}Technical University of Munich\\[4pt]
  \href{\projecturl}{\texttt{\projecturl}}
}

\makeatletter
\g@addto@macro\@maketitle{\vspace{-13.5pt}\input{fig/teaser}}
\makeatother

\begin{document}
\maketitle
\input{sec/0_abstract}
\input{sec/1_intro_anpei}
\input{sec/2_related}
\input{sec/3_method_anpei}
\input{sec/4_experiments_anpei}
\input{sec/5_conclusion}

\section*{Acknowledgments}
This work was supported by the National Natural Science Foundation of China (Grant No.~62606405). We used Anthropic Claude and OpenAI Codex to assist with language polishing and improve the readability of the manuscript.

\clearpage
{
    \small
    \bibliographystyle{ieeenat_fullname}
    \bibliography{main}
}
\clearpage
\setcounter{page}{1}
\renewcommand{\thepage}{S\arabic{page}}
\maketitlesupplementary
\appendix
\setcounter{figure}{0}\setcounter{table}{0}\setcounter{equation}{0}
\renewcommand{\theequation}{S\arabic{equation}}
\renewcommand{\theHequation}{supp.\arabic{equation}}
\renewcommand{\theHfigure}{supp.\arabic{figure}}
\renewcommand{\theHtable}{supp.\arabic{table}}
\renewcommand{\thefigure}{S\arabic{figure}}\renewcommand{\thetable}{S\arabic{table}}
\crefname{appendix}{Sec.}{Secs.}\Crefname{appendix}{Section}{Sections}
\crefname{subappendix}{Sec.}{Secs.}\Crefname{subappendix}{Section}{Sections}
\crefname{section}{Sec.}{Secs.}\Crefname{section}{Section}{Sections}
\crefname{subsection}{Sec.}{Secs.}\Crefname{subsection}{Section}{Sections}
\input{supp/contents}

\end{document}

%% file: preamble.tex
\usepackage{cuted}
\usepackage{currfile}
\usepackage{caption}
\usepackage{microtype}

\usepackage{graphicx}
\usepackage{amsmath,amssymb}
\usepackage{booktabs}
\usepackage{multirow}
\usepackage{xspace}
\usepackage{pifont}

\newcommand{\method}{GenFusion360\xspace}
\newcommand{\projecturl}{https://sibo2rr.github.io/GenFusion360/}

\newcommand{\recon}{\mathcal{R}}
\newcommand{\diff}{\mathcal{D}_\theta}
\newcommand{\Gs}{\mathcal{G}}

\usepackage{colortbl}
\definecolor{tabhue}{RGB}{0,114,178}
\colorlet{tabfirst}{tabhue!38}
\colorlet{tabsecond}{tabhue!14}
\colorlet{tabthird}{tabhue!6}
\newcommand{\first}[1]{\cellcolor{tabfirst}#1}
\newcommand{\second}[1]{\cellcolor{tabsecond}#1}

%% file: fig/teaser.tex
\begin{minipage}{\textwidth}
  \centering
  \includegraphics[width=\linewidth]{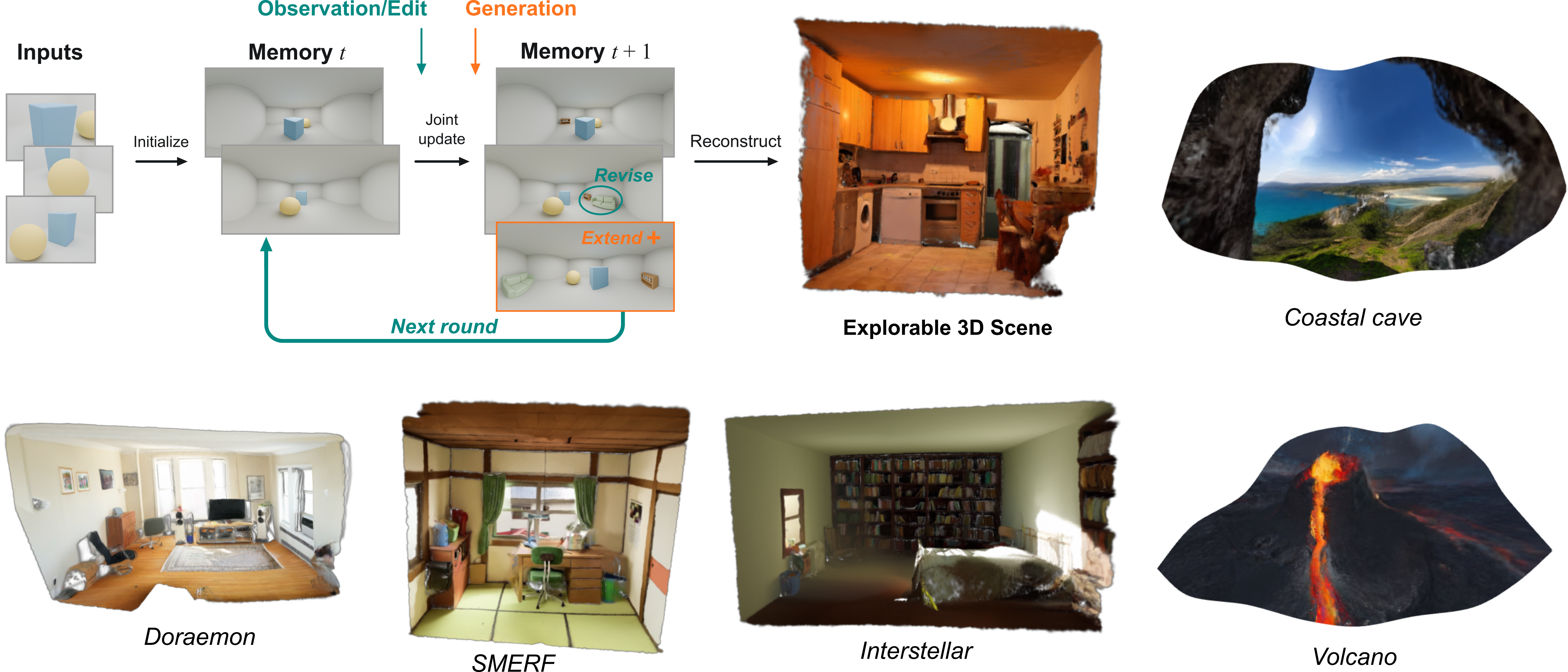}
  \captionsetup{hypcap=false}
  \captionof{figure}{
  \textbf{Scene generation through evolving panoramic memory.} Unposed photographs initialize a compact set of panoramas. Subsequent generation jointly revises retained panoramas and synthesizes additional views, incorporating new observations when available. A feed-forward model converts the memory into an explorable 3D Gaussian scene. Surrounding examples show scene outputs.
  }
  \label{fig:teaser}
\end{minipage}
\par\vspace{22pt}

%% file: sec/0_abstract.tex
\begin{abstract}

We present \method, a method that generates and progressively revises explorable 3D scenes through an evolving panoramic memory.
This memory consists of a compact set of panoramas at distinct camera centers, preserving image-space appearance across rounds while providing broad coverage, parallax, and complementary visibility.
Given unposed perspective photographs, a feed-forward model reconstructs an initial scene, whose renderings guide a diffusion model to jointly generate the panoramas.
As exploration proceeds, the diffusion model jointly revises relevant panoramas and generates additional ones, allowing existing and new content to be coordinated.
New input images, whether captured or edited, guide revisions to the relevant scene memory, while the retained memory provides appearance context.
The same reconstruction model converts the panoramic memory into an explorable 3D Gaussian scene in a feed-forward pass.
Experiments demonstrate improved novel-view quality and scene coverage, and correction of generated content when new observations arrive.

\end{abstract}

%% file: sec/1_intro_anpei.tex
\section{Introduction}
\label{sec:intro}

Feed-forward reconstruction models can now recover high-fidelity 3D scenes from a few unposed photographs, but their coverage remains limited by what the photographs observe.
Multi-view and video diffusion models extend this coverage by synthesizing additional views, enabling generative reconstruction beyond the observed regions and progressive scene exploration.
The resulting scene may be explored further or revised by a user, so its generated content must remain open to change.
We study how to coordinate reconstruction and generation to preserve scene appearance and geometry while supporting revision and expansion.

Generative reconstruction leverages diffusion priors to constrain unseen regions~\cite{wu2024reconfusion} or synthesize additional views for reconstruction~\cite{gao2024cat3d,zhou2025seva,szymanowicz2025bolt3d}.
For progressive generation, ViewCrafter~\cite{yu2024viewcrafter}, GEN3C~\cite{ren2025gen3c}, and GenFusion~\cite{wu2025genfusion} use reconstructed geometry to guide synthesis, while Lyra~2~\cite{shen2026lyra2} retrieves geometrically aligned history frames and trains against drift.
Covering a broad scene with perspective views, however, can require more images than a generator can synthesize jointly.
Disagreements across separately generated views, compounded by camera estimation errors, can produce layered surfaces and floaters during reconstruction.

Multi-view panoramic methods provide broader coverage per viewpoint and support joint synthesis or progressive exploration~\cite{wimbauer2026stepper,li2026pano2world,sun2026abot3dworld}.
Yet exploration can expose inconsistencies in earlier completions that fixed historical views cannot resolve.
Joint revision allows existing and additional views to adjust together instead of forcing new views to accommodate these errors.
Users may also edit a rendered perspective view and expect the change to propagate to other viewpoints, requiring updates to the stored panoramas.
Both settings call for a memory that retains scene context while allowing its content to change.

We present \method, a method that reconstructs and expands 3D scenes through an \emph{evolving panoramic memory} (\cref{fig:teaser}).
The memory consists of posed panoramas at a few distinct camera centers.
Each panorama covers all viewing directions, while different centers provide parallax and complementary visibility for 3D reconstruction. Together, they provide broad scene coverage with few images, allowing selected existing views to be revised jointly with additional views within the generator’s limited view budget. Retaining these panoramas as images also preserves appearance context for subsequent rounds. To use this memory for both generation and reconstruction, we train both models to process perspective, panoramic, and mixed view sets.
Given unposed photographs, the reconstruction model produces an initial Gaussian scene whose renderings guide panoramic generation, with the photographs supplying appearance detail.
We then reconstruct these panoramas into an explorable Gaussian scene and retain them as context for later generation, closing the two-model loop.

In subsequent rounds, the diffusion model reads retained panoramas and jointly predicts replacements at selected cameras and new panoramas at additional cameras.
Existing and newly generated content can thus be adjusted together, with the retained images providing appearance context throughout the update.
When new photographs arrive, the old panoramas supply appearance context, while visibility and depth agreement restrict rendering guidance to regions supported by all photographs received so far.
Panoramas overlapping the observations are regenerated alongside additional views; the others remain unchanged.
The reconstruction model converts the updated memory into a Gaussian scene, and the panoramas remain available for the next round.
Updates reuse both models without per-scene optimization or supplying the full photograph history to the generator.

We evaluate \method on ScanNet++ and Replica using three to nine input photographs, measuring novel view synthesis quality and geometric completeness.
It achieves the highest PSNR in all settings.
We evaluate whether a few panoramas can replace dozens of perspective images as scene context for reconstruction on HABI-12K~\cite{wu2026habi12ksyntheticindoorworld}.
Six panoramas achieve comparable PSNR to 32 perspective images using only 37.5\% of their input tokens.
We further demonstrate that incorporating new observations into this memory improves previously generated content.
On the evaluated panoramic benchmarks, the reconstruction model also achieves the best pose accuracy and novel-view synthesis quality, with the lowest point-cloud errors in most settings.

In summary, we make the following contributions:
\begin{itemize}
  \setlength{\itemsep}{0pt}
  \setlength{\parsep}{0pt}
  \item \textbf{A method built around evolving panoramic memory.} A compact set of posed panoramas links reconstruction and continued 3D generation, retaining image-space appearance and multi-view geometric constraints across~rounds.
  \item \textbf{Joint memory revision and expansion.} Existing and additional panoramas are generated together so that observations and generated extensions can reshape the memory, with observation-supported rendering conditions guiding corrections when new photographs arrive.
  \item \textbf{A reconstruction--generation loop across camera projections.} A feed-forward model predicts depth, cameras, and Gaussians from perspective, panoramic, or mixed inputs; a diffusion model supports both projections for conditioning and output. These interfaces let generated views re-enter either model without per-scene optimization.
\end{itemize}

%% file: sec/2_related.tex
\section{Related Work}
\label{sec:related}

\paragraph{Feed-forward reconstruction.}
DUSt3R~\cite{wang2024dust3r} and MASt3R~\cite{leroy2024mast3r} predict geometry from unposed image pairs. Subsequent methods process many views with a recurrent state~\cite{wang2025cut3r}, alternating frame-wise and global attention~\cite{wang2025vggt,wang2026vggtomega}, or permutation-equivariant architectures~\cite{wang2025pi3,lin2025da3,dvlt}.
Other methods directly predict 3D Gaussians from posed~\cite{charatan2024pixelsplat,chen2024mvsplat} or unposed images on top of the geometry backbones above~\cite{ye2025noposplat,jiang2025anysplat,liu2025worldmirror}.
Anchor3DGS~\cite{ye2026anchor3dgs} aggregates visible-view features at sampled 3D anchors and decodes local Gaussian groups; AnchorSplat~\cite{zhang2026anchorsplat} likewise uses an anchor-aligned representation guided by geometric priors. GlobalSplat~\cite{itkin2026globalsplat} instead decodes a compact scene from global scene tokens.
Panoramic reconstruction models estimate geometry~\cite{li2026argus,guo2026panovggt,ji2026casamaestro,bozic2026pager} or Gaussians from panoramas~\cite{zhang2025pansplat,chen2025splatter360,wang2026cylindersplat,ren2025panosplatt3r}.
OmniSplat~\cite{lee2025omnisplat} adapts perspective-trained feed-forward reconstruction to omnidirectional images through a Yin-Yang grid.
Wid3R~\cite{jung2026wid3r}, CAM3R~\cite{guruprasad2026cam3r}, and MEOW~\cite{li2026meow} process images of different camera models in one network, but only predict geometry.
Our reconstruction model accepts perspective images and panoramas and predicts a shared Gaussian scene. It provides spatial guidance from photographs and reconstructs the generated panoramas.

\paragraph{Generative reconstruction.}
Generative reconstruction combines learned synthesis priors with geometry estimation to complete sparsely observed scenes.
ReconFusion~\cite{wu2024reconfusion} and subsequent work~\cite{gao2024cat3d,szymanowicz2025bolt3d} generate new context views using image diffusion models.
Video diffusion models are either trained for varying numbers of inputs and target trajectories~\cite{zhou2025seva,kang2026geonvs} or conditioned on point clouds estimated from the perspective images~\cite{yu2024viewcrafter,liu2026reconx,ren2025gen3c}.
The generated views are then used to optimize a 3D representation per scene or are decoded into Gaussians by a feed-forward network~\cite{zhang2025spatialcrafter,bahmani2026lyra,chen2026vggtdiff}.
Gen3R~\cite{huang2026gen3r} jointly generates appearance and geometry latents, while GIFSplat~\cite{chen2026gifsplat} iterates generative refinement and feed-forward Gaussian reconstruction without test-time gradient optimization.
DiffusionGS~\cite{cai2025diffusiongs} predicts Gaussians within a diffusion denoiser, and Free-Range Gaussians~\cite{shabanov2026freerange} performs flow matching over Gaussian parameters.
Several methods additionally condition generation on a reconstruction; MVSplat360~\cite{chen2024mvsplat360} renders Gaussian features into a video diffusion model's latent space.
3DGS-Enhancer~\cite{liu2024enhancer} restores the renderings of a sparse-view 3DGS with a video diffusion model. GenFusion~\cite{wu2025genfusion} repeats this for several rounds along a trajectory and refits the scene on the repaired frames.
Difix3D+ and later methods~\cite{wu2025difix3d,yin2026gsfixer,wang2026artifactworld,artifixer2026,vuong2026fixanything} remove artifacts from rendered novel views, while GaMO and related works~\cite{huang2025gamo,shen2026s2c,ni2026g4splat,tang2026vidsplat,huang2026leveling3d,gao2026gscompleter} outpaint the input views or inpaint renderings along planned trajectories.
Generating broad coverage with perspective views can exceed a generator's joint frame budget. In iterative pipelines that feed reconstructed renderings back into generation, reconstruction errors can also propagate across rounds.
We jointly generate a few panoramas and retain them as appearance context. During observation-driven updates, rendering guidance is restricted to regions supported by the photographs received so far.

\paragraph{Panoramic and persistent scene generation.}
Panoramas provide broad coverage for scene generation~\cite{yang2024layerpano3d,wang2026one2scene}.
Panoramic video models synthesize camera trajectories~\cite{ji2025campvg,liu2026omniroam,yang2025matrix3d,zhang2025video360}; PanoWorld-X~\cite{yin2026panoworldx} incorporates sphere-aware attention and panoramic camera conditioning.
SphericalDreamer~\cite{schnepf2026sphericaldreamer} lifts and fuses multiple generated panoramas into navigable scenes, while Stepper~\cite{wimbauer2026stepper} and PanoWorld~\cite{su2026panoworld} expand scenes with successive panorama sets.
Pano2World~\cite{li2026pano2world} and ABot-3DWorld~0~\cite{sun2026abot3dworld} render a proxy scene to guide the generation of panoramas, and the latter takes multiple perspective images as input.
PanoPlane~\cite{qureshi2026panoplane} and PanoImager~\cite{xu2026panoimager} complete panoramas for sparse-view reconstruction.
For persistent generation, WorldMem~\cite{xiao2025worldmem} and VMem~\cite{li2025vmem} retrieve historical views to maintain consistency.
Video World Models with Long-term Spatial Memory~\cite{wu2025spatialmemory} and WorldStereo~\cite{zhang2026worldstereo} combine geometric memory with historical appearance information.
EvoWorld~\cite{wang2025evoworld} alternates panoramic video generation with feed-forward reconstruction and updates a point-cloud memory whose renderings guide later generation.
PermaVid~\cite{yang2026permavid} supports edit-driven memory invalidation and updates.
Our focus is observation-driven revision: new photographs guide joint regeneration of retained and additional panoramas, and the same images undergo feed-forward Gaussian reconstruction. The scene can evolve beyond one generation's frame budget while retaining image-level appearance context.

%% file: sec/3_method_anpei.tex
\section{Method}
\label{sec:method}

\input{fig/global_gs_head}
\input{fig/streaming_update}

Given unposed perspective photographs of a static scene, \method reconstructs an explorable 3D Gaussian scene~\cite{kerbl20233dgs} and revises or extends it as new observations arrive or exploration proceeds.
We describe memory initialization and update, then the reconstruction and generation models, both reused without per-scene optimization.

\paragraph{Notation and overview.}
We denote the feed-forward reconstruction model by $\recon$ and the multi-view diffusion model with parameters $\theta$ by $\diff$.
A camera $\pi$ comprises its pose and projection parameters.
The memory at round $t$ is
\begin{equation}
  \mathcal{C}_t=\{(P_{t,k},\pi_{t,k})\}_{k=1}^{K_t}
  \label{eq:context}
\end{equation}
where $k$ indexes the $K_t$ retained equirectangular images $P_{t,k}$ and their cameras $\pi_{t,k}$.
We distinguish the renderable scene $\Gs_t$, reconstructed from $\mathcal C_t$, from the conditioning scene $\Gs_t^{\mathrm{cond}}$, reconstructed from photographs to guide generation.

For the update from $\mathcal C_t$ to $\mathcal C_{t+1}$, $\mathcal C_t^{\mathrm{sel}}$ denotes the memory entries selected for replacement, $\mathcal S_t$ the source image--camera pairs, and $\Pi_t$ the target cameras for revised and additional views.
The rendering conditions $\mathcal F_t$ comprise masked target-view color images and aligned confidence maps.
The prediction $\widehat{\mathcal V}_t$ pairs generated images with prescribed target cameras, which are inputs, not predictions.
Here, $t$ indexes memory updates, not diffusion timesteps.

\subsection{Memory and Initialization}
\label{sec:context}

Panoramas provide broad directional coverage with few images, allowing selected memory views and additional views to be generated jointly within a limited view budget.
Distinct camera centers provide parallax and complementary visibility for reconstruction.
Images in $\mathcal C_t$ retain appearance context for $\diff$; $\recon$ converts them and their cameras into $\Gs_t$.

\paragraph{Initialization.}
Given the initial photographs, $\recon$ estimates their cameras, depth, and an initial Gaussian scene.
We render this scene at a set of panoramic target cameras to obtain color images and aligned confidence maps.
Conditioned on the posed photographs, target cameras, and renderings, $\diff$ jointly generates the panoramas that form the initial memory $\mathcal C_0$.
The photographs supply appearance, while the renderings locate observed content in the target views.
We then pass $\mathcal C_0$ and its known cameras to $\recon$ to obtain $\Gs_0$.
We retain the panoramas as memory and the input photographs for joint reconstruction with later observations.

\subsection{Memory Update}
\label{sec:update}

Earlier completions may become inconsistent with new observations or newly explored regions.
Retained panoramas provide appearance context while selected views are predicted again jointly with additional views.

\paragraph{Reconstructing the observations.}
When new photographs arrive, we pass them together with the previously retained perspective photographs to $\recon$.
This estimates their geometry and cameras and produces $\Gs_t^{\mathrm{cond}}$.
We exclude generated panoramas to avoid feeding earlier completions back as observation-based geometric guidance.
For expansion without new photographs, conditioning images are rendered from the initial photographs' reconstruction.

\paragraph{Sources and target cameras.}
For an observation-driven update, $\mathcal C_t^{\mathrm{sel}}$ contains panoramas overlapping the new observations; $\Pi_t$ combines their cameras with any additional panoramic cameras.
We construct $\mathcal S_t$ from these panoramas and the new photographs, whose cameras come from the joint reconstruction above.
Each retained panorama is anchored to the camera center of a corresponding historical photograph, with a fixed relative orientation.
After reconstruction, we update the panoramic camera center and orientation using the newly estimated pose of that photograph, and render the conditioning images at the updated panoramic cameras.
When expanding without new photographs, the source images are retained panoramas and the targets include existing panoramas selected for revision and the additional views.
An existing camera can therefore occur in both the source and target sets: its source image is context, while its target image is a new prediction.

\paragraph{Observation-supported rendering conditions.}
Even a reconstruction from photographs can contain predictions outside the observed regions, so we restrict rendering guidance to content supported by those photographs.
We render $\Gs_t^{\mathrm{cond}}$ at the target cameras to obtain color images and aligned confidence maps.
We retain a rendered pixel only if its corresponding 3D point is visible in at least one reference photograph and its projected depth agrees with the predicted depth in that photograph.
The reference photographs are all images received so far for observation-driven updates and the initial images for pure expansion.
All remaining pixels are masked in both the rendered color images and confidence maps.
The resulting $\mathcal F_t$ leaves masked regions to be inferred from image context and the learned prior.

\paragraph{Joint prediction and memory replacement.}
The generator predicts all target views together:
\begin{equation}
  \widehat{\mathcal V}_t
  =\diff(\mathcal S_t;\,\Pi_t,\,\mathcal F_t)
  \label{eq:gen}
\end{equation}
Predictions at existing cameras replace the selected panoramas; predictions at additional cameras extend the memory:
\begin{equation}
  \mathcal C_{t+1}
  =(\mathcal C_t\setminus\mathcal C_t^{\mathrm{sel}})
    \cup\widehat{\mathcal V}_t
  \label{eq:memory_update}
\end{equation}
Unselected panoramas remain unchanged.
The same reconstruction model converts $\mathcal C_{t+1}$ and its cameras into $\Gs_{t+1}$.
Earlier photographs are reused by $\recon$, but are not supplied again as image context to $\diff$.
\cref{fig:streaming_update} illustrates how successive observations revise previously generated content at fixed panoramic viewpoints.

\subsection{Mixed-Projection Generation}
\label{sec:diffusion}

The loop moves from perspective observations to panoramic memory and reuses that memory alongside new observations.
Both models therefore support these projections and their mixtures.
The generator implements \cref{eq:gen} with either projection in its source and target sets.

\paragraph{Camera and image conditioning.}
We adapt a video diffusion transformer~\cite{framecrafter,chen2026vggtdiff} to process mixed-projection view sets.
Images are encoded into latents using a variational autoencoder (VAE).
We represent cameras by per-pixel Pl\"ucker rays in a common coordinate frame and concatenate the ray map and a projection flag to each image latent.
Source images supply clean latents through the backbone's image-conditioning channels.
Target latents are jointly denoised using the source images and camera conditions.

For each target, we also VAE-encode the masked color rendering in $\mathcal F_t$ and concatenate it to the target latent together with its aligned confidence map.
Camera rays specify the target view, renderings supply spatial guidance, and source images retain texture detail.

\paragraph{Projection sampling.}
Training uses full panoramas and perspective crops from panoramic scenes, together with perspective datasets.
We sample source and target projections to cover all four perspective--panoramic combinations.
This allows the same generator to initialize memory from photographs and later use panoramas, optionally mixed with new photographs, as source images.

\input{tables/exp_sparse_recon}

\subsection{Mixed-Projection Reconstruction}
\label{sec:recon}

The reconstruction model processes photographs during initialization and observation-driven updates, and posed panoramas after generation.
We fine-tune the recurrent transformer of D\'ej\`a View~\cite{dvlt} jointly on perspective images and panoramas, supporting mixed inputs.
It predicts per-pixel camera rays and radial distances, which unproject either image type into a shared 3D coordinate frame.
Known poses, intrinsics, and depth can be supplied as input tokens, with each prior enabled at random during training.
This supports camera estimation from unposed inputs and reconstruction with the known cameras of generated views.

\paragraph{Global Gaussian head.}
To reconcile overlapping views before predicting surface primitives, we aggregate their features at shared 3D anchors sampled on the fused point cloud and decode a common Gaussian set (\cref{fig:global_gs_head}).
Unlike per-pixel Gaussian prediction~\cite{charatan2024pixelsplat,chen2024mvsplat}, this head combines multi-view evidence before decoding.
Each anchor pools features from visible views to initialize a query, which cross-attends to the geometry backbone's per-view features using world-coordinate RoPE.
Neighboring anchors exchange information through local KNN attention over 16 neighbors in 3D, avoiding quadratic global self-attention.
Each refined query decodes four child Gaussians.
This head coordinates surface predictions during reconstruction, complementing the joint prediction of images by the generator.

%% file: fig/global_gs_head.tex
\begin{figure}[t]
  \centering
  \includegraphics[width=\linewidth]{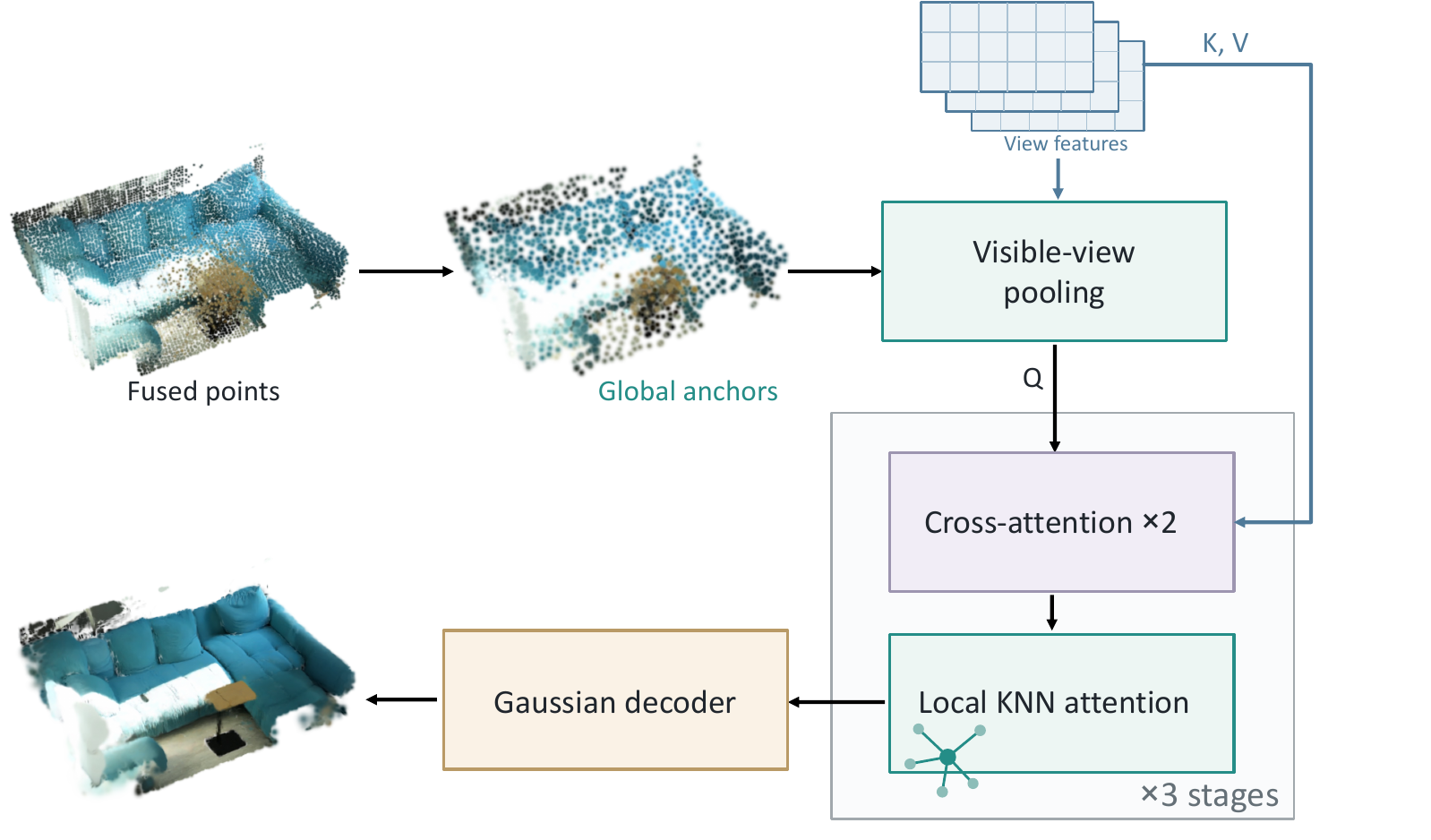}
\vspace{-3pt}
  \caption{\textbf{Global Gaussian decoding.} We decode a shared Gaussian scene from anchors sampled on the fused point cloud. Visible-view pooling initializes anchor queries, which aggregate multi-view features through cross-attention with world-coordinate RoPE and exchange information through local attention between neighboring anchors. Each refined query predicts four Gaussians. Points and anchors are subsampled for visualization.}
  \label{fig:global_gs_head}
\vspace{-6pt}
\end{figure}

%% file: fig/streaming_update.tex
\begin{figure*}[t]
\centering
\includegraphics[width=\textwidth]{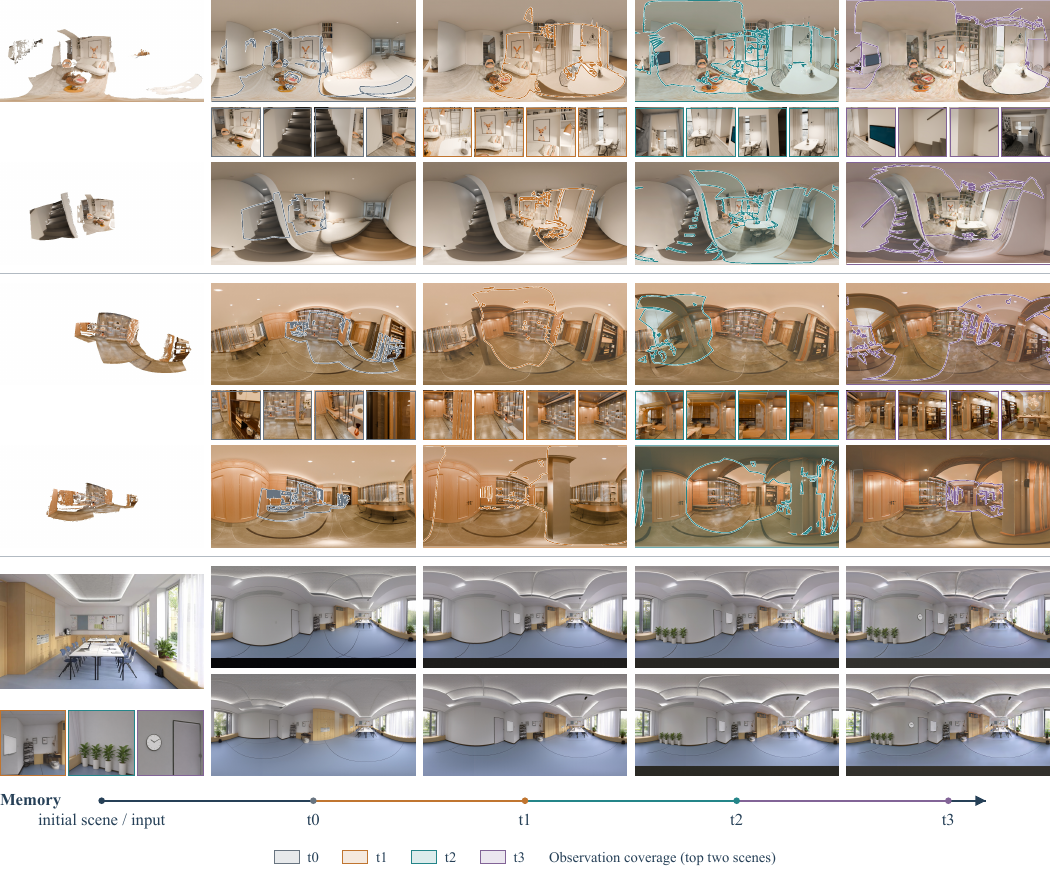}
\vspace{-3pt}
\caption{\textbf{Revising panoramic memory with observations and edits.}
Each scene shows two fixed panoramic viewpoints from initialization ($t_0$) through three updates ($t_1$--$t_3$).
The top two scenes receive four photographs per round, shown between the panoramas; shading marks their joint visibility using ground-truth geometry for visualization only.
The bottom example illustrates user-guided scene editing: one edited perspective view guides joint updates of both panoramas. The three edited inputs appear below the initial image, ordered left to right.
The leftmost column shows the initial reconstruction (top, unsupported regions in white) or input image (bottom).}
\label{fig:streaming_update}
\vspace{-6pt}
\end{figure*}

%% file: tables/exp_sparse_recon.tex
\begin{table*}[t]
\centering
\caption{\textbf{Scene generation from sparse perspective images.} Results for 3, 6, and 9 inputs are averaged separately over 50 ScanNet++ scenes and eight Replica scenes. Prec., Rec., and F denote geometric precision, recall, and F-score (\%) at a 5\,cm matching threshold after CUT3R-style alignment~\cite{wang2025cut3r}; PSNR is in dB. Image metrics evaluate held-out renderings of the final 3D scenes. Dark and light blue indicate the best and second-best values within each dataset and input count, including ties.}

\vspace{-3pt}
\label{tab:sparse_recon}
\footnotesize
\setlength{\tabcolsep}{2.2pt}
\resizebox{\textwidth}{!}{\begin{tabular}{ll cccccc cccccc cccccc}
\toprule
& & \multicolumn{6}{c}{3 views} & \multicolumn{6}{c}{6 views} & \multicolumn{6}{c}{9 views} \\
\cmidrule(lr){3-8}\cmidrule(lr){9-14}\cmidrule(lr){15-20}
 & Method & Prec.$\uparrow$ & Rec.$\uparrow$ & F$\uparrow$ & PSNR$\uparrow$ & SSIM$\uparrow$ & LPIPS$\downarrow$ & Prec.$\uparrow$ & Rec.$\uparrow$ & F$\uparrow$ & PSNR$\uparrow$ & SSIM$\uparrow$ & LPIPS$\downarrow$ & Prec.$\uparrow$ & Rec.$\uparrow$ & F$\uparrow$ & PSNR$\uparrow$ & SSIM$\uparrow$ & LPIPS$\downarrow$ \\
\midrule
\multirow{7}{*}{\rotatebox[origin=c]{90}{ScanNet++}} & DA3~\cite{lin2025da3} & 9.3 & 46.3 & 15.1 & 12.78 & 0.597 & 0.576 & 14.0 & 59.5 & 22.2 & 15.30 & 0.672 & 0.508 & 17.5 & 65.8 & 27.0 & 16.89 & 0.703 & 0.466 \\
 & WorldMirror 2.0~\cite{hyworld2026} & \second{26.3} & 40.5 & \second{31.1} & 11.16 & 0.493 & 0.549 & \second{41.4} & \second{62.1} & \second{48.5} & 14.13 & 0.605 & \second{0.472} & \second{54.1} & \second{74.5} & \second{62.0} & 16.24 & 0.658 & \first{0.425} \\
\cmidrule(lr){2-20}
 & SEVA~\cite{zhou2025seva} & 13.0 & \second{49.1} & 20.2 & \second{13.21} & 0.594 & \second{0.540} & 15.2 & 55.2 & 23.6 & \second{15.74} & 0.674 & 0.476 & 16.4 & 57.5 & 25.3 & 17.37 & 0.716 & 0.440 \\
 & AnyRecon~\cite{chen2026anyrecon} & 10.0 & 43.3 & 15.9 & 12.69 & \second{0.602} & 0.571 & 13.6 & 53.0 & 21.4 & 15.16 & 0.667 & 0.503 & 14.7 & 55.2 & 22.8 & 16.58 & 0.707 & 0.468 \\
 & ArtiFixer~\cite{artifixer2026} & 13.5 & 45.3 & 20.4 & 12.75 & 0.600 & 0.547 & 18.7 & 57.2 & 27.8 & 15.66 & \second{0.687} & 0.475 & 22.3 & 64.5 & 32.7 & \second{17.58} & \second{0.726} & 0.438 \\
 & Difix3D~\cite{wu2025difix3d} & 25.8 & 38.2 & 29.9 & 10.67 & 0.448 & 0.570 & 38.9 & 58.6 & 45.7 & 14.22 & 0.594 & 0.483 & 48.8 & 72.6 & 57.6 & 17.02 & 0.680 & \second{0.429} \\
\cmidrule(lr){2-20}
 & \textbf{\method{} (Ours)} & \first{43.4} & \first{59.3} & \first{49.7} & \first{15.64} & \first{0.676} & \first{0.506} & \first{59.6} & \first{75.6} & \first{66.5} & \first{18.13} & \first{0.721} & \first{0.453} & \first{64.7} & \first{81.3} & \first{71.9} & \first{19.17} & \first{0.736} & 0.435 \\
\midrule
\multirow{7}{*}{\rotatebox[origin=c]{90}{Replica}} & DA3~\cite{lin2025da3} & 12.3 & 33.9 & 17.5 & 15.08 & \second{0.677} & 0.504 & 30.5 & 57.5 & 39.4 & 19.04 & 0.756 & 0.405 & 36.1 & 63.9 & 45.4 & 20.14 & 0.766 & 0.377 \\
 & WorldMirror 2.0~\cite{hyworld2026} & 31.3 & 33.3 & 32.1 & 12.68 & 0.538 & 0.494 & \second{61.1} & 67.0 & 63.6 & 17.98 & 0.701 & \second{0.390} & 71.9 & 78.8 & 75.0 & 19.44 & 0.727 & \second{0.370} \\
\cmidrule(lr){2-20}
 & SEVA~\cite{zhou2025seva} & 9.6 & \second{50.7} & 16.0 & 12.46 & 0.580 & 0.541 & 13.3 & 64.8 & 21.8 & 17.26 & 0.711 & 0.449 & 15.1 & 68.2 & 24.5 & 18.54 & 0.741 & 0.404 \\
 & AnyRecon~\cite{chen2026anyrecon} & 6.4 & 44.6 & 11.2 & 14.27 & 0.641 & 0.513 & 12.3 & 60.2 & 20.2 & 18.06 & 0.730 & 0.420 & 14.5 & 64.2 & 23.4 & 20.29 & 0.766 & 0.373 \\
 & ArtiFixer~\cite{artifixer2026} & 17.0 & 48.0 & 24.2 & \second{15.55} & 0.665 & 0.477 & 30.2 & 64.8 & 40.2 & \second{20.93} & \second{0.784} & 0.395 & 34.2 & 73.2 & 45.9 & 23.11 & 0.812 & 0.379 \\
 & Difix3D~\cite{wu2025difix3d} & \second{33.6} & 36.1 & \second{34.6} & 13.04 & 0.550 & \second{0.462} & 60.5 & \second{70.2} & \second{64.8} & 19.92 & 0.765 & \first{0.331} & \second{73.1} & \second{83.2} & \second{77.7} & \second{23.16} & \first{0.826} & \first{0.290} \\
\cmidrule(lr){2-20}
 & \textbf{\method{} (Ours)} & \first{51.3} & \first{62.3} & \first{56.1} & \first{19.00} & \first{0.756} & \first{0.438} & \first{71.3} & \first{81.9} & \first{76.1} & \first{23.03} & \first{0.801} & 0.399 & \first{74.4} & \first{85.4} & \first{79.4} & \first{24.18} & \second{0.813} & 0.391 \\
\bottomrule
\end{tabular}}
\vspace{-6pt}
\end{table*}

%% file: sec/4_experiments_anpei.tex
\section{Experiments}
\label{sec:exp}

We evaluate scene generation from sparse photographs through the quality and coverage of the resulting 3D scenes, followed by the compactness of panoramic scene context and the revision of generated content.
We also evaluate the reconstruction model separately as the component that converts panoramas into renderable scenes.

\subsection{Experimental Setup}
\label{sec:setup}

\paragraph{Datasets.}
We evaluate scene generation from sparse photographs on 50 scenes of the ScanNet++~\cite{yeshwanth2023scannetpp} semantic test split and on the eight Replica~\cite{straub2019replica} scans.
In each scene, farthest point sampling selects nine input images, with the first three and six forming nested subsets for the sparser settings, and the remaining views serve as targets for all settings.
For the separate reconstruction-model evaluation, we assess geometry estimation on Realsee3D~\cite{li2026argus}, Replica, and 360Loc~\cite{huang2024360loc}, and novel view synthesis from two panoramas on the Replica benchmark, the 360Loc atrium samples, and the HABI-12K benchmark~\cite{wu2026habi12ksyntheticindoorworld}.

\paragraph{Baselines.}
For scene generation from sparse photographs, we compare three types of baseline: feed-forward reconstruction models DepthAnything3~\cite{lin2025da3} and WorldMirror~2.0~\cite{hyworld2026}; generative view synthesis models SEVA~\cite{zhou2025seva} and AnyRecon~\cite{chen2026anyrecon}; and generative repair methods ArtiFixer~\cite{artifixer2026} and Difix3D~\cite{wu2025difix3d}.
The views generated or repaired by the latter four are fitted with per-scene optimization.
For ArtiFixer and Difix3D, we estimate an initial point cloud and optimize a Gaussian scene from the input images before applying repair.
For the reconstruction component, we compare with Argus~\cite{li2026argus}, PanoVGGT~\cite{guo2026panovggt}, and Wid3R~\cite{jung2026wid3r} for geometry estimation, and with PanSplat~\cite{zhang2025pansplat}, CylinderSplat~\cite{wang2026cylindersplat}, Splatter-360~\cite{chen2025splatter360}, and PanoSplatt3R~\cite{ren2025panosplatt3r} for novel view synthesis.
We run all baselines with their official code and checkpoints on the same inputs and targets as ours.

\paragraph{Metrics.}
To evaluate the generated scenes, we compare their novel-view renderings with full target images using PSNR, SSIM, and LPIPS~\cite{zhang2018lpips}.
Precision, recall, and F-score for geometry recovered from rendered depth measure how accurately and completely these scenes cover reference surfaces.
Following the alignment procedure in CUT3R~\cite{wang2025cut3r}, we align each predicted scene to the ground-truth point cloud using a scene-level scale and depth-direction translation, followed by rigid ICP, identically for all methods.
We then compute geometry scores using a 5\,cm nearest-neighbor Euclidean distance threshold after 2\,cm voxel downsampling, retaining our full input-and-target view pool; the supplementary material details the protocol.
For panoramic images, we use WS-PSNR~\cite{sun2017wspsnr}, SSIM, and LPIPS.
The separate reconstruction-model evaluation additionally reports pose AUC at $5^\circ$, radial-depth absolute relative error (AbsRel), and point-cloud accuracy, completeness, and normal consistency.

\paragraph{Implementation details.}
The diffusion model adapts Wan2.1-I2V-14B~\cite{wan2025wan} with rank-128 LoRA~\cite{hu2022lora} and is trained on $480\times960$ frames with up to 20 frames per sample, counting both input and target frames together, on 8 H100 GPUs.
At inference, we sample all target frames jointly with 50 Euler steps and a guidance scale of 2, and use the exponential moving average (EMA) weights at training step 12,000.
For the sparse-view generation and memory-update experiments in Tables~\ref{tab:sparse_recon} and~\ref{tab:memory_update}, we provide the input camera poses and intrinsics.
For sparse-view scene generation, we additionally condition the diffusion model on a scene description automatically generated from an input photograph by a vision-language model.
The reconstruction model is fine-tuned from the backbone of D\'ej\`a View~\cite{dvlt} on panoramic and perspective datasets, and the Gaussian head is then trained on top of the frozen backbone with L1 and LPIPS losses, using a data mixture in which panoramas make up half of each epoch.
In all experiments, we use the same reconstruction model with $262{,}144$ anchors.
For scene generation, we select target camera centers by farthest point sampling over the input cameras. We generate three panoramas from three inputs and six panoramas from either six or nine inputs.

\subsection{Scene Generation from Sparse Views}
\label{sec:exp_sparse}

\input{fig/sparse_recon}

\cref{tab:sparse_recon} evaluates scene generation conditioned on 3, 6, and 9 perspective images.
We assess the generated panoramas through the Gaussian scene reconstructed solely from these images and their prescribed cameras; input photographs are not reused in this final reconstruction.
The scores therefore measure the complete generation--reconstruction pipeline.

\paragraph{Appearance quality.}
The generated scenes achieve the highest PSNR in all six settings and the highest SSIM in five. PSNR gains over the strongest baseline are 2.4, 2.4, and 1.6\, dB on ScanNet++, and 3.5, 2.1, and 1.0 \,dB on Replica for 3, 6, and 9 inputs, respectively.

\paragraph{Scene coverage.}
\method achieves the highest aligned F-score and recall in all six settings.
With three input images, recall exceeds the strongest baseline by 10.2 percentage points on ScanNet++ and 11.6 on Replica.
These gains reflect broader surface coverage with a better precision--recall balance.
In \cref{fig:sparse_recon}, our scenes contain more complete room surfaces, while WorldMirror~2.0 and ArtiFixer leave holes and SEVA exhibits scattered points and distorted structures.
Thus, three or six generated panoramas support both novel-view appearance and scene coverage.

\subsection{Scene Evolution through Panoramic Memory}
\label{sec:exp_memory}

\input{fig/projection_budget}

\paragraph{Panoramic memory as compact scene context.}
\cref{fig:projection_budget} shows that a small panoramic context carries sufficient scene information to support reconstruction across viewpoints.
Panoramic inputs achieve higher novel-view PSNR at every matched patch-token budget.
Six panoramas match the PSNR of 32 perspective images (21.52 vs.\ 21.48\,dB) using only 37.5\% of their input tokens; eight panoramas reach 21.95\,dB with half the token budget.
These results establish panoramas as compact scene context for 3D reconstruction.

\input{tables/exp_memory_update}

\paragraph{Revising generated content.}
We test whether new observations can correct previously generated panoramas.
For the experiment in \cref{tab:memory_update}, four photographs initialize two panoramas; four complementary photographs then guide joint revision of these panoramas and generation of two additional ones, following \cref{sec:update}.
All eight received photographs are jointly reconstructed to provide observation-supported rendering conditions, while the generator uses the retained panoramas and four new photographs as image context.
Across 10 HABI-12K benchmark scenes, we evaluate the same 20 original panoramas against ground truth before and after updating, averaging full-image metrics within each scene and then across scenes.
Updating improves WS-PSNR from 14.29 to 18.53\,dB and SSIM from 0.5507 to 0.6646, while reducing LPIPS from 0.4693 to 0.3101, demonstrating correction of existing scene content at the original viewpoints.
The top two examples in \cref{fig:streaming_update} illustrate successive revisions over three updates, using two fixed panoramic viewpoints per scene.
We also consider user-guided scene editing, allowing users to revise unwanted content in a generated scene.
In the bottom example of \cref{fig:streaming_update}, one edited perspective view specifies the requested change, and both retained panoramas are updated jointly to propagate it consistently across viewpoints.

\subsection{Reconstruction Model Evaluation}
\label{sec:exp_pano_recon}

\input{tables/exp_pano_recon}

To assess reconstruction from panoramic memory, we evaluate the reconstruction model independently of generation on panoramic benchmarks.
\cref{tab:pano_recon} reports geometry estimation and novel view synthesis. Each evaluation sample receives equal weight; for view synthesis, target-view scores are first averaged within each sample. Dataset-level results and aggregation details are provided in the supplementary material.
For geometry, our model achieves the highest pose AUC and normal consistency, and the lowest point-cloud accuracy and completeness errors, with 2, 4, and 8 input panoramas.
Increasing inputs from 2 to 8 reduces accuracy error from 0.167 to 0.138 and completeness error from 0.208 to 0.144.

For two-panorama view synthesis, we outperform PanoSplatt3R by about 2.5\,dB WS-PSNR under both given and estimated poses, with higher SSIM and lower LPIPS.
\mbox{Estimated} poses reduce WS-PSNR by only 0.12\,dB.

%% file: fig/sparse_recon.tex
\begin{figure}[t]
  \centering
  \includegraphics[width=\columnwidth]{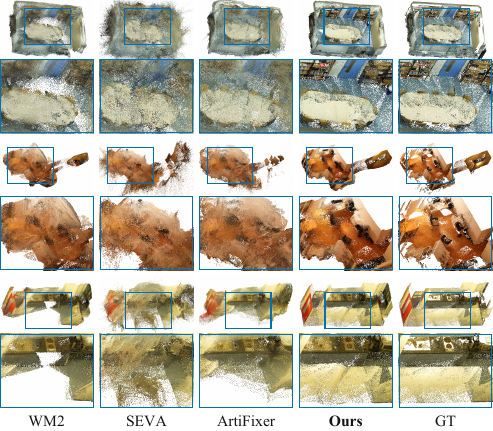}
\vspace{-3pt}
  \caption{\textbf{Scene coverage from sparse inputs on ScanNet++.}
From top to bottom, the three examples use 3, 6, and 9 input photographs, respectively. Our method reconstructs more complete room surfaces in the highlighted regions.
Predicted point clouds are obtained from rendered depth and RGB at held-out viewpoints; the ground-truth reference uses mesh depth and reference RGB.
Blue boxes mark enlarged regions; all methods share a viewpoint and ceiling cutaway per example. WM2 denotes WorldMirror~2.0.}
  \label{fig:sparse_recon}
\vspace{-6pt}
\end{figure}

%% file: fig/projection_budget.tex
\begin{figure}[!tb]
\centering
\includegraphics[width=.96\linewidth,trim=0 7 0 2,clip]{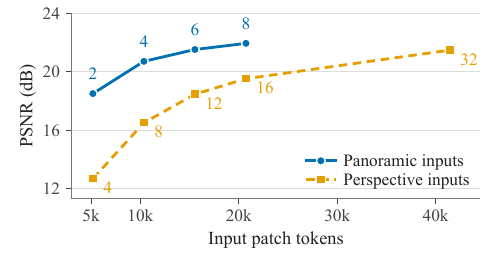}
\vspace{-3pt}
\caption{\textbf{Panoramas as compact scene context for reconstruction.}
We compare projections on HABI-12K with the same model.
We average PSNR over shared held-out views, then over scenes. Labels show input counts.
Six panoramas give similar PSNR to 32 perspective images at 37.5\% of their patch tokens.}
\label{fig:projection_budget}
\end{figure}

%% file: tables/exp_memory_update.tex
\begin{table}[t]
\centering
\caption{\textbf{Revision of existing panoramic memory.} Full-image metrics compare the same two original panoramas per scene before and after incorporating four new photographs. Scores are averaged per scene, then across 10 HABI-12K benchmark scenes.}
\vspace{-3pt}
\label{tab:memory_update}
\small
\setlength{\tabcolsep}{4pt}
\begin{tabular}{@{}lrrr@{}}
\toprule
Panoramic memory & WS-PSNR$\uparrow$ & SSIM$\uparrow$ & LPIPS$\downarrow$ \\
\midrule
Before update & 14.29 & 0.5507 & 0.4693 \\
After update & \textbf{18.53} & \textbf{0.6646} & \textbf{0.3101} \\
\midrule
Change & +4.24 & +0.1139 & $-0.1592$ \\
\bottomrule
\end{tabular}
\end{table}

%% file: tables/exp_pano_recon.tex
\begin{table}[t]
\centering
\caption{\textbf{Evaluation of the panoramic reconstruction model.}
(a) Geometry estimation from $K$ unposed panoramas on Replica, 360Loc, and Realsee3D.
(b) Novel-view synthesis from two panoramas on Replica, 360Loc, and HABI-12K, with ground-truth poses (GT) or poses estimated from RGB inputs (RGB).
Results are pooled across datasets with equal weight per evaluation sample.
Dark and light blue indicate the best and second-best results within each input-count or pose setting. Metric definitions are in \cref{sec:setup}.}
\label{tab:pano_recon}
\label{tab:pano_geom}
\label{tab:pano_nvs}
\footnotesize
\setlength{\tabcolsep}{2pt}
\begin{tabular}{@{}clccccc@{}}
\toprule
\multicolumn{7}{@{}l}{\textit{(a) Panoramic geometry estimation}} \\
\midrule
$K$ & Method & AUC$_5\uparrow$ & AbsRel$\downarrow$ & Acc.$\downarrow$ & Comp.$\downarrow$ & N.C.$\uparrow$ \\
\midrule
\multirow{4}{*}{2} & Argus~\cite{li2026argus} & 78.3 & 0.125 & 0.364 & 0.483 & 0.865 \\
 & PanoVGGT~\cite{guo2026panovggt} & \second{90.1} & 0.107 & \second{0.214} & \second{0.248} & \second{0.888} \\
 & Wid3R~\cite{jung2026wid3r} & 54.5 & \first{0.070} & 0.272 & 0.475 & 0.796 \\
 & \method & \first{93.4} & \second{0.101} & \first{0.167} & \first{0.208} & \first{0.907} \\
\cmidrule(lr){1-7}
\multirow{4}{*}{4} & Argus~\cite{li2026argus} & 75.3 & 0.120 & 0.346 & 0.432 & 0.855 \\
 & PanoVGGT~\cite{guo2026panovggt} & \second{89.0} & 0.101 & \second{0.189} & \second{0.206} & \second{0.879} \\
 & Wid3R~\cite{jung2026wid3r} & 55.4 & \first{0.068} & 0.249 & 0.388 & 0.782 \\
 & \method & \first{93.4} & \second{0.094} & \first{0.144} & \first{0.167} & \first{0.904} \\
\cmidrule(lr){1-7}
\multirow{4}{*}{8} & Argus~\cite{li2026argus} & 73.0 & 0.118 & 0.355 & 0.422 & 0.839 \\
 & PanoVGGT~\cite{guo2026panovggt} & \second{87.3} & 0.103 & \second{0.174} & \second{0.176} & \second{0.863} \\
 & Wid3R~\cite{jung2026wid3r} & 56.8 & \first{0.070} & 0.222 & 0.319 & 0.770 \\
 & \method & \first{94.0} & \second{0.096} & \first{0.138} & \first{0.144} & \first{0.889} \\
\midrule
\multicolumn{7}{@{}l}{\textit{(b) Panoramic novel view synthesis}} \\
\midrule
Pose & Method & \multicolumn{2}{c}{WS-PSNR$\uparrow$} & SSIM$\uparrow$ & \multicolumn{2}{c}{LPIPS$\downarrow$} \\
\midrule
\multirow{5}{*}{GT} & PanSplat~\cite{zhang2025pansplat} & \multicolumn{2}{c}{13.71} & 0.434 & \multicolumn{2}{c}{0.559} \\
 & CylinderSplat~\cite{wang2026cylindersplat} & \multicolumn{2}{c}{15.35} & 0.471 & \multicolumn{2}{c}{0.543} \\
 & Splatter-360~\cite{chen2025splatter360} & \multicolumn{2}{c}{15.36} & 0.467 & \multicolumn{2}{c}{0.480} \\
 & PanoSplatt3R~\cite{ren2025panosplatt3r} & \multicolumn{2}{c}{\second{16.19}} & \second{0.516} & \multicolumn{2}{c}{\second{0.444}} \\
 & \method & \multicolumn{2}{c}{\first{18.68}} & \first{0.654} & \multicolumn{2}{c}{\first{0.394}} \\
\midrule
\multirow{2}{*}{RGB} & PanoSplatt3R~\cite{ren2025panosplatt3r} & \multicolumn{2}{c}{\second{16.11}} & \second{0.515} & \multicolumn{2}{c}{\second{0.444}} \\
 & \method & \multicolumn{2}{c}{\first{18.56}} & \first{0.646} & \multicolumn{2}{c}{\first{0.397}} \\
\bottomrule
\end{tabular}
\end{table}

%% file: sec/5_conclusion.tex
\section{Conclusion}
\label{sec:conclusion}

We presented \method, which couples joint scene generation and revision with feed-forward reconstruction through an evolving panoramic memory, without per-scene optimization.
Experiments demonstrate improved novel-view quality and scene coverage, correction with new observations, and compact reconstruction context.
\paragraph{Limitations and future work.} Training mainly uses indoor scenes because annotated outdoor panoramas are scarce. Despite some outdoor generalization, we will extend training to outdoor panoramic videos using rendering losses or other self-supervised objectives without ground-truth poses.

%% file: supp/contents.tex
\input{supp/01_overview}
\input{supp/02_training_data_and_objectives}
\input{supp/03_training_and_inference}
\input{supp/03b_post_reconstruction_repair}

\input{supp/04_panoramic_reconstruction_results}

\input{supp/05_panoramic_vs_perspective}

\input{supp/06_memory_revision}

\input{supp/07_ablation}

\input{supp/08_panoramic_video_comparison}

\input{supp/09_scope_and_limitations}

\clearpage
\input{fig/supp_sparse_view_cases}
\clearpage
\begingroup
\makeatletter
\setlength{\@dblfpsep}{12pt}
\makeatother
\input{fig/supp_panoramic_nvs_cases}
\input{fig/supp_panoramic_video_cases}
\clearpage
\endgroup

%% file: supp/01_overview.tex
\section{Overview}
\label{sec:supp_overview}

This supplementary material provides implementation details, evaluation protocols, and additional analyses for \href{\projecturl}{\method}.

Sections~\ref{sec:supp_data} and~\ref{sec:supp_implementation} describe the training data, objectives, implementation, and sparse-view geometry evaluation protocol.
Section~\ref{sec:supp_post_reconstruction_repair} extends the sparse-view comparison to post-reconstruction repair.
Section~\ref{sec:supp_pano_recon} presents evaluation settings and dataset-level results for panoramic reconstruction and novel view synthesis.
Section~\ref{sec:supp_projection_budget} extends the panoramic-versus-perspective reconstruction comparison to appearance quality, geometric accuracy and coverage, runtime, and memory.
Section~\ref{sec:supp_memory_revision} evaluates panoramic memory over three updates on the initially visible region and the full panorama.
Section~\ref{sec:supp_ablations} studies rendering and text conditioning, and Sec.~\ref{sec:supp_video_comparison} compares with panoramic video generation models. Section~\ref{sec:supp_limitations} discusses the scope and limitations of the evaluations.
\vspace{-3pt}

%% file: supp/02_training_data_and_objectives.tex
\section{Training Data and Objectives}
\label{sec:supp_data}

\subsection{Training Data}

The geometry backbone and Gaussian head are trained on overlapping mixtures of panoramic and perspective datasets, with perspective datasets following MapAnything~\cite{keetha2026mapanything}.
Both stages use panoramas from Realsee~\cite{li2026argus}, Gibson~\cite{xia2018gibson}, Matterport3D~\cite{chang2017matterport3d}, ScanNet++~\cite{yeshwanth2023scannetpp}, 3D-FRONT~\cite{fu20213dfront}, InternScenes~\cite{zhong2025internscenes}, OmniRooms~\cite{song2026unisharp}, HABI-12K~\cite{wu2026habi12ksyntheticindoorworld}, ASE~\cite{avetisyan2024scenescript}, and CM-EVS~\cite{liu2026cmevs}.
We also use Stanford 2D-3D-S~\cite{armeni2017joint} for the geometry backbone and InteriorGS~\cite{miao2026interiorgs} and HM3D-MVL~\cite{solarte2024roomlayout} (rendered from HM3D~\cite{ramakrishnan2021hm3d}) for the Gaussian head.
For diffusion training, we retain datasets with high visual realism, including Matterport3D~\cite{chang2017matterport3d}, Realsee~\cite{li2026argus}, Gibson~\cite{xia2018gibson}, Stanford 2D-3D-S~\cite{armeni2017joint}, ScanNet++~\cite{yeshwanth2023scannetpp}, HABI-12K~\cite{wu2026habi12ksyntheticindoorworld}, InteriorGS~\cite{miao2026interiorgs}, DL3DV~\cite{ling2024dl3dv}, MegaDepth~\cite{li2018megadepth}, and BlendedMVS~\cite{yao2020blendedmvs}.

\subsection{Generation Objective}

\paragraph{Conditional flow matching.}
Let $z_k$ be the VAE latent of frame $k$, $\epsilon_k\sim\mathcal N(0,I)$, and $\sigma\in[0,1]$ the noise level. The noised latent and regression target are
\begin{equation}
  z_{\sigma,k}=(1-\sigma)z_k+\sigma\epsilon_k
  \qquad v_k^*=\epsilon_k-z_k
\end{equation}
The conditioning $y$ comprises source-image latents, camera rays, projection indicators, target rendering conditions, and text. Write the predicted velocity as $\widehat v_{\sigma,k}=v_\theta(z_\sigma,\sigma;y)_k$. Let $\Omega_z$ contain the valid latent cells in target frames, excluding source and padded frames. The loss is
\begin{equation}
 \begin{aligned}
 \ell_\sigma&=\frac{1}{C_z|\Omega_z|}
  \sum_{(k,u)\in\Omega_z}\|\widehat v_{\sigma,k}(u)-v_k^*(u)\|_2^2\\
 \mathcal L_{\mathrm{gen}}&=\mathbb E_{\sigma,\epsilon}
  [w(\sigma)\ell_\sigma]
 \end{aligned}
 \label{eq:supp_flow_loss}
\end{equation}
where $C_z$ is the number of latent channels. The normalization gives each sample a mean error over its valid target cells and channels, rather than increasing its weight with the number of targets. Timesteps are sampled from the Wan training schedule with shift 5, and $w$ is its timestep-dependent training weight. Source images enter through clean conditioning latents and do not contribute to the regression loss.
\vspace{-3pt}
\paragraph{Rendering and text conditions.}
Training renderings are produced by a frozen reconstruction model with camera-pose and perspective-intrinsic priors enabled. The configuration caps rendering inputs at 12 views, including a separate maximum of five full panoramas. Masked color renderings are VAE-encoded and supplied with aligned confidence maps.
Image-conditioning dropout has probability 0.1; rendering dropout is configured at 0.15. Text is obtained from a Qwen3.5-9B~\cite{qwen2026qwen35} description of the middle input view and encoded with the pretrained text encoder, with text dropout probability 0.1.

\subsection{Reconstruction Objectives}

\paragraph{Geometry backbone.}
The backbone predicts rays and radial distances for both projections. Its training objective is
\begin{equation}
\begin{split}
 \mathcal L_{\mathrm{geom}}={}&
 \mathcal L_{\mathrm{point}}+\mathcal L_{\mathrm{ray}}+
 \mathcal L_{\mathrm{camera}}\\
 &+\mathcal L_{\mathrm{range}}+
 \lambda_s(t)\mathcal L_{\mathrm{scale}}
\end{split}
\end{equation}
where $\lambda_s(t)=0.1\min(t/1000,1)$ at training step $t$.
The point loss measures Euclidean distance between predicted and ground-truth world points after normalizing each point cloud by its mean distance from the reference origin over valid pixels. The ray loss combines a cosine direction error and an $L_1$ origin error. The camera loss supervises translation and quaternion rotation with $L_1$ errors, together with a perspective-only field-of-view term of weight 0.5. Ray origins and camera translations use the same scene-scale normalization as the point maps; ray and camera supervision remain active where depth labels are missing.

\paragraph{Range and confidence supervision.}
Let $\langle\cdot\rangle_w$ denote a mean over valid depth pixels, weighted by $\cos(\text{latitude})$ for panoramas and uniformly for perspective images. The range objective is
\begin{equation}
 \mathcal L_{\mathrm{range}}
 =\left\langle c\,|\widetilde d-d^*|-0.2\log c\right\rangle_w
 +\mathcal L_{\mathrm{edge}}
\end{equation}
where $c$ is predicted depth confidence and $\widetilde d,d^*$ are normalized predicted and ground-truth radial distances. Without a valid pose baseline, each is divided by its own point-cloud scale. With pose priors and a nonzero baseline $b$, the raw predicted range is first multiplied by $b$, and both ranges are divided by the ground-truth point-cloud scale. Here $b$ is the median nonzero pairwise distance between distinct input camera centers. Confidence is parameterized as $c=\min(1+\exp(a),1000)$ for predicted logit $a$. The edge term compares spatial range differences at four scales, wraps horizontally for panoramas, and is enabled only for data marked as synthetic/dense; it is not confidence-weighted.

For samples with a valid pose baseline, an additional scale constraint is
\begin{equation}
 \mathcal L_{\mathrm{scale}}
 =\left\langle
 \operatorname{Huber}_{1}\!\left(\log\frac{b\widehat d}{d_{\mathrm{gt}}}\right)
 \right\rangle_w
\end{equation}
where $\widehat d$ is the raw predicted radial distance and $d_{\mathrm{gt}}$ is the unnormalized ground-truth range. This term has no confidence weighting or fitted scale, and is zero when pose priors are absent or all input camera centers coincide. Geometry losses are computed per scene and then averaged over the batch.

\paragraph{Gaussian rendering loss.}
The RGB loss for target views combines an $L_1$ photometric term with a perceptual term.
\begin{equation}
 \mathcal L_{\mathrm{RGB}}=
 \mathcal L_{1}+0.5\,\mathcal L_{\mathrm{LPIPS}}
 \label{eq:supp_gs_loss}
\end{equation}
For target images $I_v$, renderings $\widehat I_v$, and binary supervision masks $M_v$, let $A=\max(1,\sum_{v,u}M_v(u))$. The masked losses are
\begin{equation}
\begin{aligned}
 \mathcal L_{1}&=
 \frac{1}{A}\sum_{v,u}M_v(u)
 \|\widehat I_v(u)-I_v(u)\|_1\\
 \mathcal L_{\mathrm{LPIPS}}&=
 \frac{1}{A}\sum_{v,u}M_v(u)\,\ell_{\mathrm{VGG}}
 (M_v\odot\widehat I_v,M_v\odot I_v)(u)
\end{aligned}
\end{equation}
where $\ell_{\mathrm{VGG}}$ is the spatial VGG-LPIPS map, and the sums cover target views across the batch. Each panoramic target is evaluated through six $256\times256$ cubemap faces. We restrict target-view supervision to valid pixels with rendered opacity above 0.1. Where applicable, we additionally use ground-truth depth to mask regions that are not visible from the input views.

%% file: supp/03_training_and_inference.tex
\section{Implementation and Evaluation Protocol}
\label{sec:supp_implementation}

\subsection{Training and Inference Configuration}

The generator adapts Wan2.1-I2V-14B~\cite{wan2025wan} using rank-128 LoRA~\cite{hu2022lora} with LoRA scale 128. It is trained on eight H100 GPUs with one sample per GPU and two gradient-accumulation steps, giving an effective batch of 16 samples. AdamW uses $\beta_1=0.9$ and $\beta_2=0.999$. The saved configuration specifies learning rates $5\times10^{-5}$ for the backbone adapters and $10^{-4}$ for the conditioning parameters, weight decay 0.01, gradient clipping at 1, and 1,000 warmup steps followed by cosine decay toward 10\% of the initial learning rate over a 20,000-step schedule. EMA is updated every four optimizer steps with configured decay 0.999 and warmup enabled.

We use 50 Euler sampling steps and schedule shift 5. We use guidance scale 2 for the reported generation experiments. Sparse-view scene generation and the panoramic video comparison use image-derived text descriptions. The quantitative memory-update experiments use empty text conditioning and seed 0. Target latents start from pure noise.

The Gaussian reconstruction experiments use the 15,000-step head checkpoint and $262{,}144$ anchor slots, with four child Gaussians per valid anchor. The backbone remains frozen during Gaussian-head training.

\subsection{Sparse-View Geometry Evaluation}
\label{sec:supp_sparse_geometry}

\paragraph{Point clouds.}
For the sparse-view scene generation results on ScanNet++~\cite{yeshwanth2023scannetpp} and Replica~\cite{straub2019replica}, we use the same pool of input and target cameras for every method. We back-project predicted and reference depth with the evaluation intrinsics and poses, sampling every fourth pixel along each image axis, and merge the points across views in world coordinates. The reference depth comes from pre-rendered mesh depth on ScanNet++ and ray casting the ground-truth meshes on Replica.

\paragraph{Alignment.}
Following CUT3R~\cite{wang2025cut3r}, we initialize alignment in the first target camera's coordinate frame. For each cloud, we compute the median depth and the median Euclidean distance to its coordinate-wise median center. We scale the prediction by the ratio of the reference to the predicted median distance, clipping the denominator to $[10^{-3},10^3]$, then translate along the camera's depth axis to match the reference median depth. We refine this initialization in world coordinates with rigid point-to-point ICP, using a 10\,cm correspondence threshold and up to 30 iterations. Both stages use the full reference cloud and the predicted points at pixels with valid reference depth. We apply the resulting transform to all predicted points.

\paragraph{Scoring.}
After alignment, we downsample the clouds using 2\,cm voxels. Precision is the fraction of predicted points from pixels with valid reference depth whose nearest reference point is less than 5\,cm away. Recall is the fraction of reference points whose nearest point in the full prediction is less than 5\,cm away. F-score is the harmonic mean of per-scene precision and recall. We average each metric over scenes separately for each dataset and input count.

\paragraph{Novel-view renderings.}
Figure~\ref{fig:supp_sparse_view_cases} compares novel view renderings on ScanNet++ and Replica with three, six, and nine input views, matching the settings in main-paper Table~\ref{tab:sparse_recon}.
Compared with the baselines, our method produces more complete renderings by filling regions that are unobserved in the input views.
For example, it fills gaps around the blue doorway in ScanNet++ and the aquarium in Replica with content consistent with the surrounding scene.

%% file: supp/03b_post_reconstruction_repair.tex
\section{Post-Reconstruction Repair}
\label{sec:supp_post_reconstruction_repair}

We extend the sparse-view comparison in main-paper Table~\ref{tab:sparse_recon} to examine the effect of repairing novel-view renderings after 3D reconstruction. Difix3D+~\cite{wu2025difix3d} and ArtiFixer3D+~\cite{artifixer2026} reapply their respective repair models to the target-view renderings from the corresponding Table~\ref{tab:sparse_recon} reconstructions. Both ArtiFixer3D+ and Ours + Repair use the released ArtiFixer 14B model with four denoising steps. Difix3D+ uses the reference-free Difix model with one denoising step at timestep 199.

Table~\ref{tab:post_reconstruction_repair} uses the same ScanNet++ and Replica splits and the same three, six, and nine input views as Table~\ref{tab:sparse_recon}. The repair pass changes the rendered RGB images while keeping the reconstructed scenes and rendered depths fixed, so each variant inherits the geometry scores of its parent reconstruction. We evaluate the repaired RGB images with the same full-image PSNR, SSIM, and LPIPS and the same per-scene averaging as Table~\ref{tab:sparse_recon}.
\input{tables/supp_post_reconstruction_repair}

%% file: tables/supp_post_reconstruction_repair.tex
\begin{table*}[t]
\centering
\caption{\textbf{Sparse-view scene generation with post-reconstruction repair.}
We extend main-paper Table~\ref{tab:sparse_recon} on 50 ScanNet++~\cite{yeshwanth2023scannetpp} scenes and eight Replica~\cite{straub2019replica} scenes, using the same 3-, 6-, and 9-input splits.
Prec., Rec., and F are geometric precision, recall, and F-score (\%) at 5\,cm after CUT3R-style alignment~\cite{wang2025cut3r}.
PSNR is in dB. The three repair variants use the parent reconstruction for the geometry columns.
Dark and light blue mark the best and second-best available values, including ties.}

\vspace{-3pt}
\label{tab:post_reconstruction_repair}
\footnotesize
\setlength{\tabcolsep}{2.2pt}
\resizebox{\textwidth}{!}{\begin{tabular}{ll cccccc cccccc cccccc}
\toprule
& & \multicolumn{6}{c}{3 views} & \multicolumn{6}{c}{6 views} & \multicolumn{6}{c}{9 views} \\
\cmidrule(lr){3-8}\cmidrule(lr){9-14}\cmidrule(lr){15-20}
 & Method & Prec.$\uparrow$ & Rec.$\uparrow$ & F$\uparrow$ & PSNR$\uparrow$ & SSIM$\uparrow$ & LPIPS$\downarrow$ & Prec.$\uparrow$ & Rec.$\uparrow$ & F$\uparrow$ & PSNR$\uparrow$ & SSIM$\uparrow$ & LPIPS$\downarrow$ & Prec.$\uparrow$ & Rec.$\uparrow$ & F$\uparrow$ & PSNR$\uparrow$ & SSIM$\uparrow$ & LPIPS$\downarrow$ \\
\midrule
\multirow{10}{*}{\rotatebox[origin=c]{90}{ScanNet++}} & DA3~\cite{lin2025da3} & 9.3 & 46.3 & 15.1 & 12.78 & 0.597 & 0.576 & 14.0 & 59.5 & 22.2 & 15.30 & 0.672 & 0.508 & 17.5 & 65.8 & 27.0 & 16.89 & 0.703 & 0.466 \\
 & WorldMirror 2.0~\cite{hyworld2026} & \second{26.3} & 40.5 & \second{31.1} & 11.16 & 0.493 & 0.549 & \second{41.4} & \second{62.1} & \second{48.5} & 14.13 & 0.605 & 0.472 & \second{54.1} & \second{74.5} & \second{62.0} & 16.24 & 0.658 & 0.425 \\
\cmidrule(lr){2-20}
 & SEVA~\cite{zhou2025seva} & 13.0 & \second{49.1} & 20.2 & 13.21 & 0.594 & 0.540 & 15.2 & 55.2 & 23.6 & 15.74 & 0.674 & 0.476 & 16.4 & 57.5 & 25.3 & 17.37 & 0.716 & 0.440 \\
 & AnyRecon~\cite{chen2026anyrecon} & 10.0 & 43.3 & 15.9 & 12.69 & 0.602 & 0.571 & 13.6 & 53.0 & 21.4 & 15.16 & 0.667 & 0.503 & 14.7 & 55.2 & 22.8 & 16.58 & 0.707 & 0.468 \\
 & ArtiFixer~\cite{artifixer2026} & 13.5 & 45.3 & 20.4 & 12.75 & 0.600 & 0.547 & 18.7 & 57.2 & 27.8 & 15.66 & 0.687 & 0.475 & 22.3 & 64.5 & 32.7 & 17.58 & 0.726 & 0.438 \\
 & Difix3D~\cite{wu2025difix3d} & 25.8 & 38.2 & 29.9 & 10.67 & 0.448 & 0.570 & 38.9 & 58.6 & 45.7 & 14.22 & 0.594 & 0.483 & 48.8 & 72.6 & 57.6 & 17.02 & 0.680 & 0.429 \\
\cmidrule(lr){2-20}
 & \textbf{\method{} (Ours)} & \first{43.4} & \first{59.3} & \first{49.7} & \first{15.64} & 0.676 & \second{0.506} & \first{59.6} & \first{75.6} & \first{66.5} & \first{18.13} & 0.721 & 0.453 & \first{64.7} & \first{81.3} & \first{71.9} & \first{19.17} & 0.736 & 0.435 \\
\cmidrule(lr){2-20}
 & Difix3D+~\cite{wu2025difix3d} & 25.8 & 38.2 & 29.9 & 10.74 & 0.446 & 0.543 & 38.9 & 58.6 & 45.7 & 14.32 & 0.588 & \second{0.443} & 48.8 & 72.6 & 57.6 & 17.10 & 0.671 & \first{0.384} \\
 & ArtiFixer3D+~\cite{artifixer2026} & 13.5 & 45.3 & 20.4 & 14.63 & \second{0.682} & 0.529 & 18.7 & 57.2 & 27.8 & 16.84 & \second{0.723} & 0.465 & 22.3 & 64.5 & 32.7 & 18.33 & \first{0.745} & 0.433 \\
 & \textbf{Ours + Repair} & \first{43.4} & \first{59.3} & \first{49.7} & \second{15.50} & \first{0.684} & \first{0.496} & \first{59.6} & \first{75.6} & \first{66.5} & \second{17.71} & \first{0.726} & \first{0.441} & \first{64.7} & \first{81.3} & \first{71.9} & \second{18.72} & \second{0.741} & \second{0.424} \\
\midrule
\multirow{10}{*}{\rotatebox[origin=c]{90}{Replica}} & DA3~\cite{lin2025da3} & 12.3 & 33.9 & 17.5 & 15.08 & 0.677 & 0.504 & 30.5 & 57.5 & 39.4 & 19.04 & 0.756 & 0.405 & 36.1 & 63.9 & 45.4 & 20.14 & 0.766 & 0.377 \\
 & WorldMirror 2.0~\cite{hyworld2026} & 31.3 & 33.3 & 32.1 & 12.68 & 0.538 & 0.494 & \second{61.1} & 67.0 & 63.6 & 17.98 & 0.701 & 0.390 & 71.9 & 78.8 & 75.0 & 19.44 & 0.727 & 0.370 \\
\cmidrule(lr){2-20}
 & SEVA~\cite{zhou2025seva} & 9.6 & \second{50.7} & 16.0 & 12.46 & 0.580 & 0.541 & 13.3 & 64.8 & 21.8 & 17.26 & 0.711 & 0.449 & 15.1 & 68.2 & 24.5 & 18.54 & 0.741 & 0.404 \\
 & AnyRecon~\cite{chen2026anyrecon} & 6.4 & 44.6 & 11.2 & 14.27 & 0.641 & 0.513 & 12.3 & 60.2 & 20.2 & 18.06 & 0.730 & 0.420 & 14.5 & 64.2 & 23.4 & 20.29 & 0.766 & 0.373 \\
 & ArtiFixer~\cite{artifixer2026} & 17.0 & 48.0 & 24.2 & 15.55 & 0.665 & 0.477 & 30.2 & 64.8 & 40.2 & 20.93 & 0.784 & 0.395 & 34.2 & 73.2 & 45.9 & 23.11 & 0.812 & 0.379 \\
 & Difix3D~\cite{wu2025difix3d} & \second{33.6} & 36.1 & \second{34.6} & 13.04 & 0.550 & 0.462 & 60.5 & \second{70.2} & \second{64.8} & 19.92 & 0.765 & \first{0.331} & \second{73.1} & \second{83.2} & \second{77.7} & 23.16 & \first{0.826} & \first{0.290} \\
\cmidrule(lr){2-20}
 & \textbf{\method{} (Ours)} & \first{51.3} & \first{62.3} & \first{56.1} & \first{19.00} & \first{0.756} & \first{0.438} & \first{71.3} & \first{81.9} & \first{76.1} & \first{23.03} & \first{0.801} & 0.399 & \first{74.4} & \first{85.4} & \first{79.4} & \first{24.18} & \second{0.813} & 0.391 \\
\cmidrule(lr){2-20}
 & Difix3D+~\cite{wu2025difix3d} & \second{33.6} & 36.1 & \second{34.6} & 13.03 & 0.534 & 0.462 & 60.5 & \second{70.2} & \second{64.8} & 19.63 & 0.737 & \second{0.348} & \second{73.1} & \second{83.2} & \second{77.7} & 22.55 & 0.793 & \second{0.317} \\
 & ArtiFixer3D+~\cite{artifixer2026} & 17.0 & 48.0 & 24.2 & 18.28 & 0.747 & 0.459 & 30.2 & 64.8 & 40.2 & 22.34 & \second{0.797} & 0.394 & 34.2 & 73.2 & 45.9 & \second{23.75} & 0.811 & 0.384 \\
 & \textbf{Ours + Repair} & \first{51.3} & \first{62.3} & \first{56.1} & \second{18.75} & \second{0.752} & \second{0.440} & \first{71.3} & \first{81.9} & \first{76.1} & \second{22.66} & 0.795 & 0.400 & \first{74.4} & \first{85.4} & \first{79.4} & 23.71 & 0.806 & 0.392 \\
\bottomrule
\end{tabular}}
\vspace{-6pt}
\end{table*}

%% file: supp/04_panoramic_reconstruction_results.tex
\section{Panoramic Reconstruction and Novel View Synthesis}
\label{sec:supp_pano_recon}

\subsection{Reconstruction}
\label{sec:supp_pano_geometry}

\paragraph{Evaluation setting.}
We follow the geometry evaluation protocol of Argus~\cite{li2026argus} and evaluate $K\in\{2,4,8\}$ unposed panoramas on Replica~\cite{straub2019replica}, 360Loc~\cite{huang2024360loc}, and Realsee3D~\cite{li2026argus}. All methods use the same fixed input sets. We report pose AUC at $5^\circ$, radial-depth AbsRel, and point-cloud accuracy, completeness, and normal consistency.
Realsee3D and 360Loc each contribute 100 evaluation samples; Replica contributes 90, 89, and 77 samples for $K=2,4,8$, respectively. Scores are averaged over samples within each dataset. The main-paper results pool all samples with equal weight.
\vspace{-2px}
\paragraph{Dataset-level results.}
Table~\ref{tab:supp_pano_geometry_datasets} reports the results for each dataset and input count.

\input{tables/supp_pano_geometry_datasets}

\subsection{Novel View Synthesis}
\label{sec:supp_pano_nvs}

\paragraph{Evaluation setting.}
We evaluate novel view synthesis from two input panoramas on 68 Replica~\cite{straub2019replica} trajectory samples, 500 360Loc~\cite{huang2024360loc} samples, and the HABI-12K benchmark~\cite{wu2026habi12ksyntheticindoorworld}, with 3, 2, and 8 target views per sample, respectively.
We use the available Replica trajectories and target views from the Splatter-360/PanoSplatt3R benchmark~\cite{chen2025splatter360,ren2025panosplatt3r}, with our fixed wider-baseline input selection. Replica input pairs additionally satisfy at least 30\% mutual covisibility. The wider input spans for Replica and 360Loc were selected on a pilot subset included in the final evaluation. HABI-12K uses two temporally separated inputs and eight intermediate targets. All methods share the same input and target views.
\vspace{-1px}

The GT setting supplies input poses, including relative-pose correction of PanoSplatt3R's Gaussians. The Predicted setting estimates poses from images, with pose and scale alignment used only for evaluation. We score full $512\times1024$ equirectangular renderings using WS-PSNR~\cite{sun2017wspsnr}, SSIM, and VGG-LPIPS.
\vspace{-6pt}
\paragraph{Dataset-level results.}
Table~\ref{tab:supp_pano_nvs_datasets} reports the results for each dataset under both pose settings.
Figure~\ref{fig:supp_panoramic_nvs_cases} shows target-view equirectangular renderings on Replica with given input poses.
\vspace{-3px}
\input{tables/supp_pano_nvs_datasets}

%% file: tables/supp_pano_geometry_datasets.tex
\begin{table*}[t]
\centering
\caption{\textbf{Panoramic reconstruction by dataset.} Geometry estimation from $K$ unposed panoramas on Replica~\cite{straub2019replica}, 360Loc~\cite{huang2024360loc}, and Realsee3D under the Argus protocol~\cite{li2026argus}. Dark and light blue mark the best and second-best displayed values within each dataset and input count, including ties. Acc., Comp., and N.C. denote point-cloud accuracy, completeness, and normal consistency.}
\label{tab:supp_pano_geometry_datasets}
\footnotesize
\setlength{\tabcolsep}{3pt}
\resizebox{\linewidth}{!}{\begin{tabular}{cl ccccc ccccc ccccc}
\toprule
& & \multicolumn{5}{c}{Replica} & \multicolumn{5}{c}{360Loc} & \multicolumn{5}{c}{Realsee3D (real)} \\
\cmidrule(lr){3-7}\cmidrule(lr){8-12}\cmidrule(lr){13-17}
$K$ & Method & AUC$_5$$\uparrow$ & AbsRel$\downarrow$ & Acc.$\downarrow$ & Comp.$\downarrow$ & N.C.$\uparrow$
 & AUC$_5$$\uparrow$ & AbsRel$\downarrow$ & Acc.$\downarrow$ & Comp.$\downarrow$ & N.C.$\uparrow$
 & AUC$_5$$\uparrow$ & AbsRel$\downarrow$ & Acc.$\downarrow$ & Comp.$\downarrow$ & N.C.$\uparrow$ \\
\midrule
\multirow{4}{*}{2} & Argus~\cite{li2026argus} & 76.9 & 0.079 & 0.045 & 0.049 & 0.926 & 76.2 & 0.247 & 0.966 & 1.295 & 0.738 & 81.8 & \first{0.045} & \first{0.049} & \second{0.062} & \second{0.939} \\
 & PanoVGGT~\cite{guo2026panovggt} & \second{84.7} & 0.064 & \second{0.032} & \second{0.034} & \second{0.942} & \second{95.2} & 0.195 & 0.532 & \second{0.608} & 0.806 & \second{89.8} & 0.059 & 0.060 & 0.080 & 0.921 \\
 & Wid3R~\cite{jung2026wid3r} & 14.2 & \first{0.049} & 0.271 & 0.681 & 0.646 & 83.6 & \first{0.091} & \second{0.457} & 0.643 & \second{0.831} & 61.6 & 0.069 & 0.088 & 0.123 & 0.896 \\
 & \textbf{\method{}} & \first{88.4} & \second{0.057} & \first{0.029} & \first{0.030} & \first{0.949} & \first{98.4} & \second{0.194} & \first{0.408} & \first{0.514} & \first{0.834} & \first{93.0} & \second{0.048} & \second{0.051} & \first{0.061} & \first{0.942} \\
\cmidrule(lr){1-17}
\multirow{4}{*}{4} & Argus~\cite{li2026argus} & 78.8 & 0.074 & 0.037 & 0.034 & 0.917 & 70.0 & 0.236 & 0.918 & 1.163 & 0.723 & 77.4 & \first{0.044} & \second{0.048} & \second{0.057} & \second{0.933} \\
 & PanoVGGT~\cite{guo2026panovggt} & \second{89.0} & 0.057 & \second{0.026} & \second{0.026} & \second{0.939} & \second{95.7} & \second{0.183} & 0.454 & \second{0.482} & 0.803 & \second{82.3} & \second{0.057} & 0.069 & 0.090 & 0.901 \\
 & Wid3R~\cite{jung2026wid3r} & 12.5 & \first{0.044} & 0.269 & 0.598 & 0.636 & 84.1 & \first{0.091} & \second{0.400} & 0.486 & \second{0.810} & 65.0 & 0.067 & 0.079 & 0.102 & 0.884 \\
 & \textbf{\method{}} & \first{89.8} & \second{0.049} & \first{0.022} & \first{0.021} & \first{0.949} & \first{98.4} & 0.185 & \first{0.351} & \first{0.408} & \first{0.830} & \first{91.5} & \first{0.044} & \first{0.046} & \first{0.055} & \first{0.938} \\
\cmidrule(lr){1-17}
\multirow{4}{*}{8} & Argus~\cite{li2026argus} & 84.7 & 0.075 & 0.032 & 0.027 & 0.901 & 61.2 & 0.225 & 0.912 & 1.094 & 0.703 & 75.8 & \first{0.044} & \first{0.046} & \first{0.053} & \first{0.927} \\
 & PanoVGGT~\cite{guo2026panovggt} & \second{91.0} & 0.060 & \second{0.023} & \second{0.021} & \second{0.924} & \second{94.3} & \second{0.179} & 0.388 & \second{0.373} & \second{0.802} & \second{77.6} & 0.060 & 0.075 & 0.099 & 0.876 \\
 & Wid3R~\cite{jung2026wid3r} & 15.2 & \first{0.043} & 0.228 & 0.522 & 0.631 & 84.8 & \first{0.093} & \second{0.356} & \second{0.373} & 0.791 & 60.8 & 0.067 & 0.084 & 0.110 & 0.857 \\
 & \textbf{\method{}} & \first{92.8} & \second{0.051} & \first{0.020} & \first{0.018} & \first{0.934} & \first{98.1} & 0.181 & \first{0.319} & \first{0.330} & \first{0.821} & \first{90.8} & \second{0.046} & \second{0.048} & \second{0.056} & \second{0.924} \\
\bottomrule
\end{tabular}}
\end{table*}

%% file: tables/supp_pano_nvs_datasets.tex
\begin{table*}[t]
\centering
\caption{\textbf{Panoramic novel view synthesis by dataset.} Results from two input panoramas, evaluated on $512\times1024$ target panoramas from Replica~\cite{straub2019replica}, 360Loc~\cite{huang2024360loc}, and the HABI-12K benchmark~\cite{wu2026habi12ksyntheticindoorworld}. The GT setting uses ground-truth input poses. The Predicted setting estimates poses from images and uses alignment only for evaluation. Dark and light blue mark the best and second-best displayed values across both pose settings within each dataset, including ties.}
\label{tab:supp_pano_nvs_datasets}
\footnotesize
\setlength{\tabcolsep}{4pt}
\resizebox{\linewidth}{!}{\begin{tabular}{cl ccc ccc ccc}
\toprule
& & \multicolumn{3}{c}{Replica} & \multicolumn{3}{c}{360Loc} & \multicolumn{3}{c}{HABI-12K benchmark} \\
\cmidrule(lr){3-5}\cmidrule(lr){6-8}\cmidrule(lr){9-11}
Pose & Method & WS-PSNR$\uparrow$ & SSIM$\uparrow$ & LPIPS$\downarrow$
 & WS-PSNR$\uparrow$ & SSIM$\uparrow$ & LPIPS$\downarrow$
 & WS-PSNR$\uparrow$ & SSIM$\uparrow$ & LPIPS$\downarrow$ \\
\midrule
\multirow{5}{*}{GT} & PanSplat~\cite{zhang2025pansplat} & 19.44 & 0.808 & 0.274 & 12.45 & 0.353 & 0.613 & 15.58 & 0.549 & 0.499 \\
 & CylinderSplat~\cite{wang2026cylindersplat} & 19.88 & 0.797 & 0.303 & 14.44 & 0.403 & 0.584 & 16.53 & 0.564 & 0.510 \\
 & Splatter-360~\cite{chen2025splatter360} & 18.84 & 0.801 & 0.272 & 15.26 & 0.419 & 0.492 & 13.87 & 0.479 & 0.545 \\
 & PanoSplatt3R~\cite{ren2025panosplatt3r} & 20.08 & 0.816 & 0.248 & 16.01 & 0.480 & 0.454 & 14.82 & 0.496 & 0.511 \\
 & \textbf{\method{}} & \first{24.29} & \first{0.898} & \first{0.186} & \first{17.93} & \first{0.618} & \first{0.420} & \first{18.59} & \first{0.663} & \first{0.401} \\
\cmidrule(lr){1-11}
\multirow{2}{*}{Predicted} & PanoSplatt3R~\cite{ren2025panosplatt3r} & 19.78 & 0.815 & 0.248 & 16.02 & 0.483 & 0.451 & 14.50 & 0.483 & 0.519 \\
 & \textbf{\method{}} & \second{23.98} & \second{0.892} & \second{0.189} & \second{17.87} & \second{0.611} & \second{0.422} & \second{18.37} & \second{0.650} & \second{0.407} \\
\bottomrule
\end{tabular}}
\end{table*}

%% file: supp/05_panoramic_vs_perspective.tex
\section{Panoramic versus Perspective Reconstruction}
\label{sec:supp_projection_budget}

\paragraph{Experimental design.}
We compare 2/4/6/8 panoramas with 4/8/12/16 perspective images using the same reconstruction model and spatial camera-selection strategy. One panorama uses twice the patch tokens of one perspective image, giving four matched-budget comparisons. We evaluate every configuration on the HABI-12K benchmark~\cite{wu2026habi12ksyntheticindoorworld}, using twelve target perspective views per scene. We report PSNR, SSIM, LPIPS, and geometric precision, recall, and F-score.

\vspace{-6pt}
\paragraph{Results.}
Panoramas improve all six quality metrics at every matched token budget. With 20,736 patch tokens, eight panoramas improve PSNR from 19.69 to 22.00\,dB and F-score from 63.39\% to 69.42\%. Figure~\ref{fig:supp_projection_extended} also shows lower reconstruction time and similar peak memory across the four budgets.

On the 109 scenes with 32 distinct eligible perspective inputs, six panoramas and 32 perspective images achieve 21.52 and 21.48\,dB, respectively. Six panoramas use 37.5\% of the tokens, while the 32-perspective setting achieves higher SSIM and lower LPIPS.

\input{fig/projection_budget_supp}

Figure~\ref{fig:supp_projection_cases} shows renderings from panoramic and perspective inputs at the same target cameras for three matched token budgets.

\input{fig/supp_projection_cases}

%% file: fig/projection_budget_supp.tex
\begin{figure*}[t]
\centering
\includegraphics[width=\linewidth]{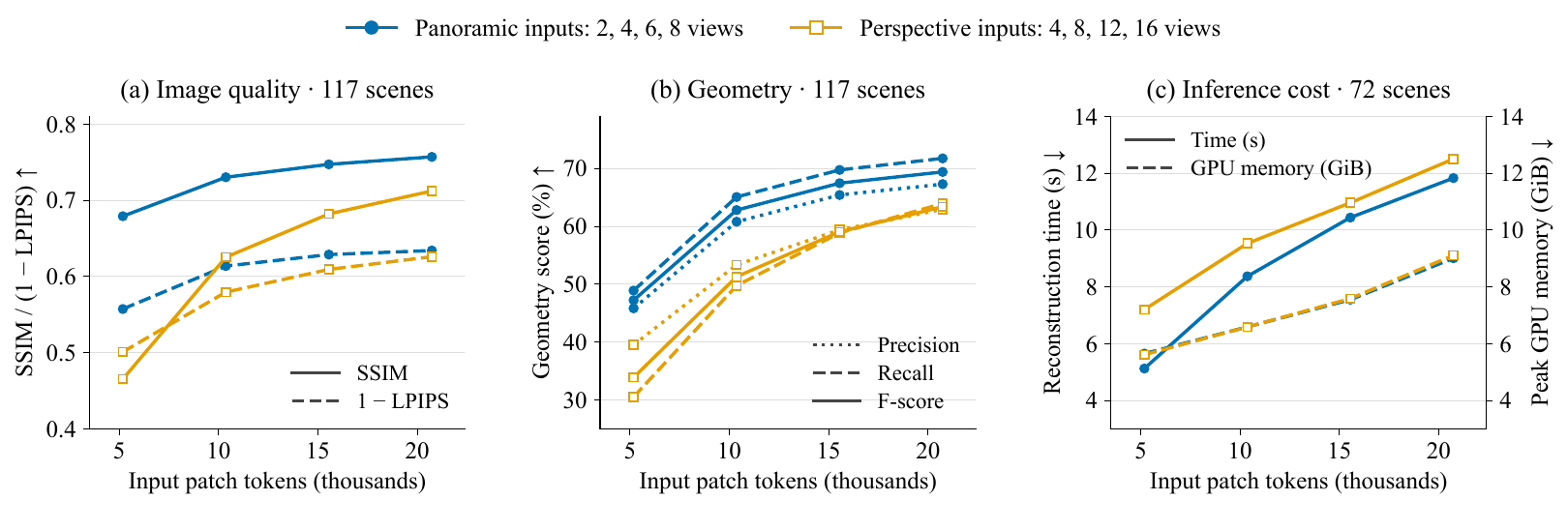}
\caption{\textbf{Quality and cost of panoramic versus perspective reconstruction.}
Color and markers identify the input projection. (a) SSIM and $1-\mathrm{LPIPS}$ share a higher-is-better axis. (b) Geometric precision, recall, and F-score share a percentage axis. Appearance and geometry metrics use the HABI-12K benchmark. (c) Reconstruction time (solid, left axis) and peak allocated GPU memory (dashed, right axis). All panels use input patch tokens on the horizontal axis. Memory includes the resident reconstruction and LPIPS models.}
\label{fig:supp_projection_extended}
\vspace{-3px}
\end{figure*}

%% file: fig/supp_projection_cases.tex
\begin{figure}[t]
\centering
\includegraphics[width=\columnwidth]{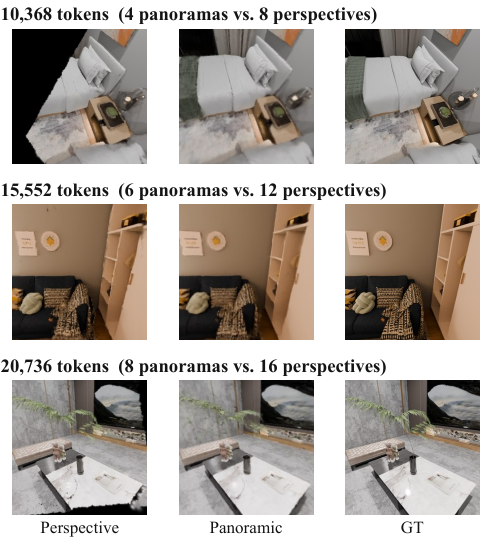}
\caption{\textbf{Reconstruction at equal patch-token budgets.}
Each row shows a target perspective image and the corresponding renderings from panoramic and perspective inputs at the indicated token budget.}
\label{fig:supp_projection_cases}
\end{figure}

%% file: supp/06_memory_revision.tex
\section{Panoramic Memory over Three Updates}
\label{sec:supp_memory_revision}

\paragraph{Observation sequence.}
We initialize two panoramic memory views from four perspective photographs in each of 20 scenes from HABI-12K~\cite{wu2026habi12ksyntheticindoorworld}. We add four distinct photographs at each of three updates and regenerate the two panoramas at their original poses. We select all observation batches before generation using depth-based visibility. At each target camera, the newly observed region in every update spans at least 7\% of the full valid spherical area. At least 2.5\% of the same area overlaps earlier observations. Mean cumulative coverage rises from 25.5\% at initialization to 84.0\% after three updates.

\vspace{-2pt}
\paragraph{Evaluation.}
For each target panorama, we fix a mask of the pixels visible from any of the four initial photographs, using depth consistency to account for occlusion. We compare every generated state with the ground-truth panorama at the same pose. Figure~\ref{fig:supp_memory_evolution} shows pixel-uniform RGB PSNR on that fixed region and over the entire panorama. We resize the ground-truth panoramas to $480\times960$ and average PSNR over the two cameras within each scene and then over scenes. Ground-truth depth is used for offline view selection and mask construction, and ground-truth RGB is used for scoring.
\vspace{-2pt}
\paragraph{Results.}
Full-panorama PSNR increases at each update and improves by 1.47\,dB after three updates. All 20 scenes improve in this metric between initialization and the final state. PSNR in the initially visible region peaks at 18.28\,dB after the first update and ends at 17.91\,dB, 0.11\,dB above initialization.

\input{fig/memory_evolution}

%% file: fig/memory_evolution.tex
\begin{figure}[t]
\centering
\includegraphics[width=\linewidth]{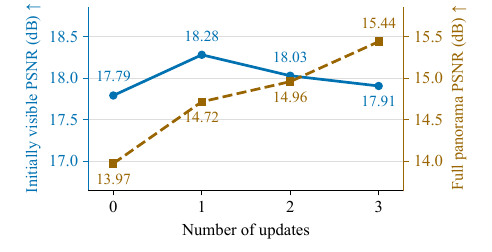}
\caption{\textbf{Panoramic memory across three updates.} The left axis shows PSNR on the fixed initial visibility mask, and the right axis shows PSNR on the full panorama. Scores use camera-matched ground truth and are averaged over 40 panoramas per state. Zero updates denotes initialization.}
\label{fig:supp_memory_evolution}
\vspace{-8pt}
\end{figure}

%% file: supp/07_ablation.tex
\section{Ablation}
\label{sec:supp_ablations}

We evaluate the rendering and text conditions on the HABI-12K benchmark~\cite{wu2026habi12ksyntheticindoorworld}. We assign 13 scenes to each input count from 4 to 12 and take the corresponding prefix of the benchmark's nested perspective-view ordering. For each scene, we jointly generate two $480\times960$ panoramas at the two farthest-apart eligible target cameras. Eligibility requires a camera center distinct from the input centers. We evaluate the full generated images against the camera-matched ground-truth panoramas using PSNR, SSIM, and VGG-LPIPS, averaging first over the two targets and then over scenes. We compute RGB-FAED between the 234 generated panoramas per setting and the 234 reference panoramas using the released PanFusion~\cite{zhang2024panfusion} autoencoder.

Table~\ref{tab:supp_generation_ablation} compares three inference settings with the same model weights, source views, target poses, and initial noise. The full model uses masked RGB renders, aligned confidence maps, and a text description of the middle input image. The rendering ablation disables both the masked RGB render and its confidence map. The text ablation uses the encoded empty string. All three settings use the 12,000-step EMA checkpoint and 50 Euler steps with schedule shift 5 and guidance scale 2.

Removing the rendering condition reduces PSNR by 2.58\,dB and increases LPIPS from 0.3515 to 0.4805. Removing text has a smaller effect, reducing PSNR by 0.13\,dB and increasing RGB-FAED from 1.9308 to 2.0220.

\input{tables/supp_generation_ablation}

%% file: tables/supp_generation_ablation.tex
\begin{table}[t]
\centering
\caption{\textbf{Conditioning ablation for panoramic generation.} Each row uses 4--12 perspective inputs and two panorama targets per scene across the HABI-12K benchmark. Dark blue marks the best score in each column.}
\label{tab:supp_generation_ablation}
\footnotesize
\setlength{\tabcolsep}{3pt}
\begin{tabular}{@{}lrrrr@{}}
\toprule
Setting & PSNR (dB)$\uparrow$ & SSIM$\uparrow$ & LPIPS$\downarrow$ & FAED$\downarrow$ \\
\midrule
w/o rendering condition & 14.22 & 0.4857 & 0.4805 & 2.7477 \\
w/o text condition & 16.67 & 0.6051 & 0.3541 & 2.0220 \\
\textbf{Ours} & \first{16.80} & \first{0.6082} & \first{0.3515} & \first{1.9308} \\
\bottomrule
\end{tabular}
\end{table}

%% file: supp/08_panoramic_video_comparison.tex
\section{Comparison with Panoramic Video Generation Models}
\label{sec:supp_video_comparison}

\paragraph{Evaluation setting.}
We compare with OmniRoam~\cite{liu2026omniroam}, Matrix-3D~\cite{yang2025matrix3d}, and PanoWorld~\cite{li2026panoworld} on the HABI-12K benchmark~\cite{wu2026habi12ksyntheticindoorworld}, using two recorded camera trajectories per scene. Each method receives the same initial panorama, and we evaluate five fixed target views per trajectory at $480\times960$ resolution. Each baseline generates 81 frames, from which we select the five evaluation frames. Our model jointly generates the five target panoramas. Known camera rotations are applied consistently for evaluation. Where applicable, input ground-truth depth is used only for scalar scale calibration, and target images are excluded from generation. We follow PanSplat~\cite{zhang2025pansplat} for WS-PSNR, SSIM, and VGG-LPIPS, averaging over views, trajectories, and scenes. We follow PanFusion~\cite{zhang2024panfusion} for RGB-FAED, using its released autoencoder trained on Matterport3D~\cite{chang2017matterport3d} at the evaluation resolution. RGB-FAED is computed over all 1,270 images per method.

\vspace{-1pt}
\paragraph{Results.}
Table~\ref{tab:supp_video_comparison} shows that our method achieves the best score on all four metrics. Figure~\ref{fig:supp_panoramic_video_cases} compares the generated panoramas at all five evaluation views of two selected trajectories.

\input{tables/supp_video_comparison}

%% file: tables/supp_video_comparison.tex
\begin{table}[t]
\centering
\caption{\textbf{Comparison with panoramic video generation models.} Results on the HABI-12K benchmark. Dark and light blue mark the best and second-best scores, respectively.}
\label{tab:supp_video_comparison}
\small
\setlength{\tabcolsep}{3pt}
\resizebox{\linewidth}{!}{\begin{tabular}{@{}lrrrr@{}}
\toprule
Method & WS-PSNR$\uparrow$ & SSIM$\uparrow$ & LPIPS$\downarrow$ & FAED$\downarrow$ \\
\midrule
OmniRoam~\cite{liu2026omniroam} & 14.79 & 0.508 & 0.454 & 2.46 \\
Matrix-3D~\cite{yang2025matrix3d} & \second{18.75} & \second{0.648} & \second{0.324} & \second{1.21} \\
PanoWorld~\cite{li2026panoworld} & 13.76 & 0.475 & 0.489 & 1.39 \\
\textbf{\method{}} & \first{18.98} & \first{0.664} & \first{0.280} & \first{0.34} \\
\bottomrule
\end{tabular}}
\end{table}

%% file: supp/09_scope_and_limitations.tex
\section{Scope and Limitations}
\label{sec:supp_limitations}

Training primarily uses indoor scenes due to the limited availability of outdoor panoramas with depth and pose annotations. The model nevertheless shows some outdoor generalization in reconstruction and rendering. Building on these capabilities, future work will explore adaptation to outdoor panoramic videos without ground-truth poses, using rendering losses or other self-supervised objectives to further scaling.

%% file: fig/supp_sparse_view_cases.tex
\begin{figure*}[p]
\centering
\includegraphics[width=\textwidth]{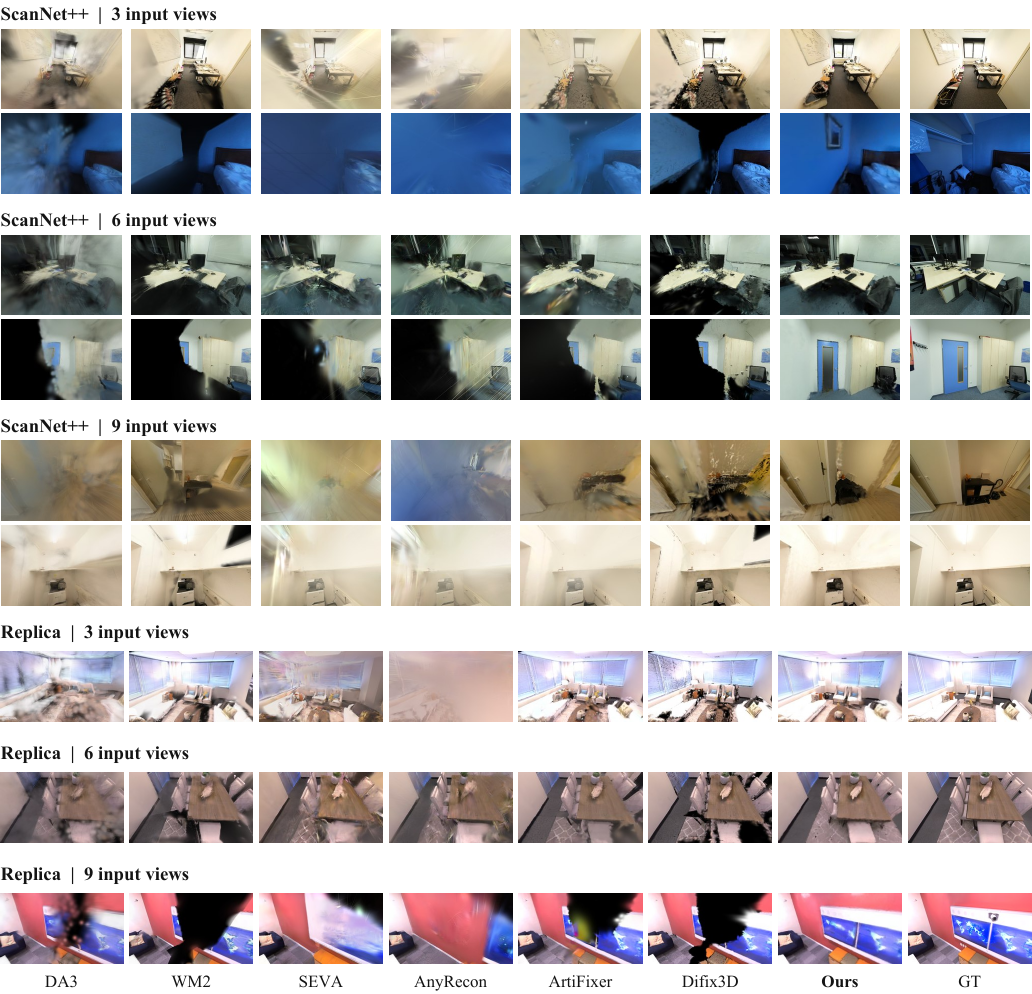}
\caption{\textbf{Sparse-view scene generation examples for main-paper Table~\ref{tab:sparse_recon}.}
Rows are grouped by dataset (ScanNet++~\cite{yeshwanth2023scannetpp} or Replica~\cite{straub2019replica}) and input-view count.
Each row shows the same target perspective camera across all methods.
Baselines are DA3~\cite{lin2025da3}, WorldMirror~2.0 (WM2)~\cite{hyworld2026}, SEVA~\cite{zhou2025seva}, AnyRecon~\cite{chen2026anyrecon}, ArtiFixer~\cite{artifixer2026}, and Difix3D~\cite{wu2025difix3d}.}
\label{fig:supp_sparse_view_cases}
\end{figure*}

%% file: fig/supp_panoramic_nvs_cases.tex
\begin{figure*}[p]
\centering
\includegraphics[width=\textwidth]{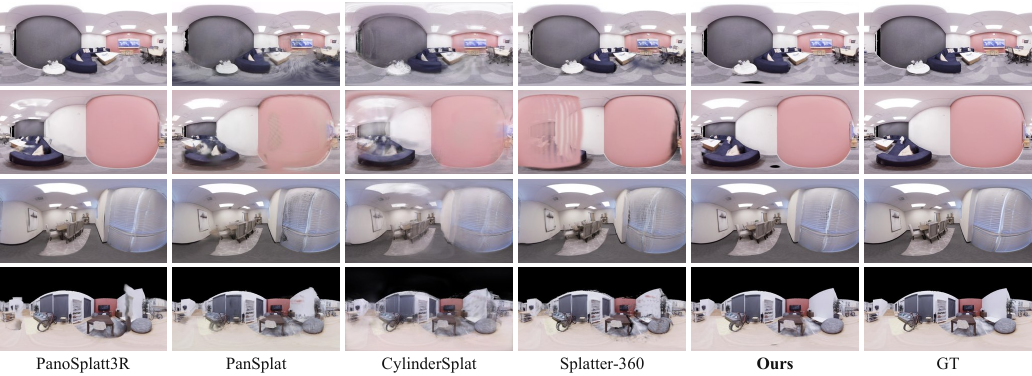}
\caption{\textbf{Novel-view synthesis from two input panoramas on Replica}~\cite{straub2019replica}.
Each row shows renderings at the same equirectangular target view. All methods use given input poses.
Baselines are PanoSplatt3R~\cite{ren2025panosplatt3r}, PanSplat~\cite{zhang2025pansplat}, CylinderSplat~\cite{wang2026cylindersplat}, and Splatter-360~\cite{chen2025splatter360}.}
\label{fig:supp_panoramic_nvs_cases}
\end{figure*}

%% file: fig/supp_panoramic_video_cases.tex
\begin{figure*}[p]
\centering
\includegraphics[width=0.84\textwidth]{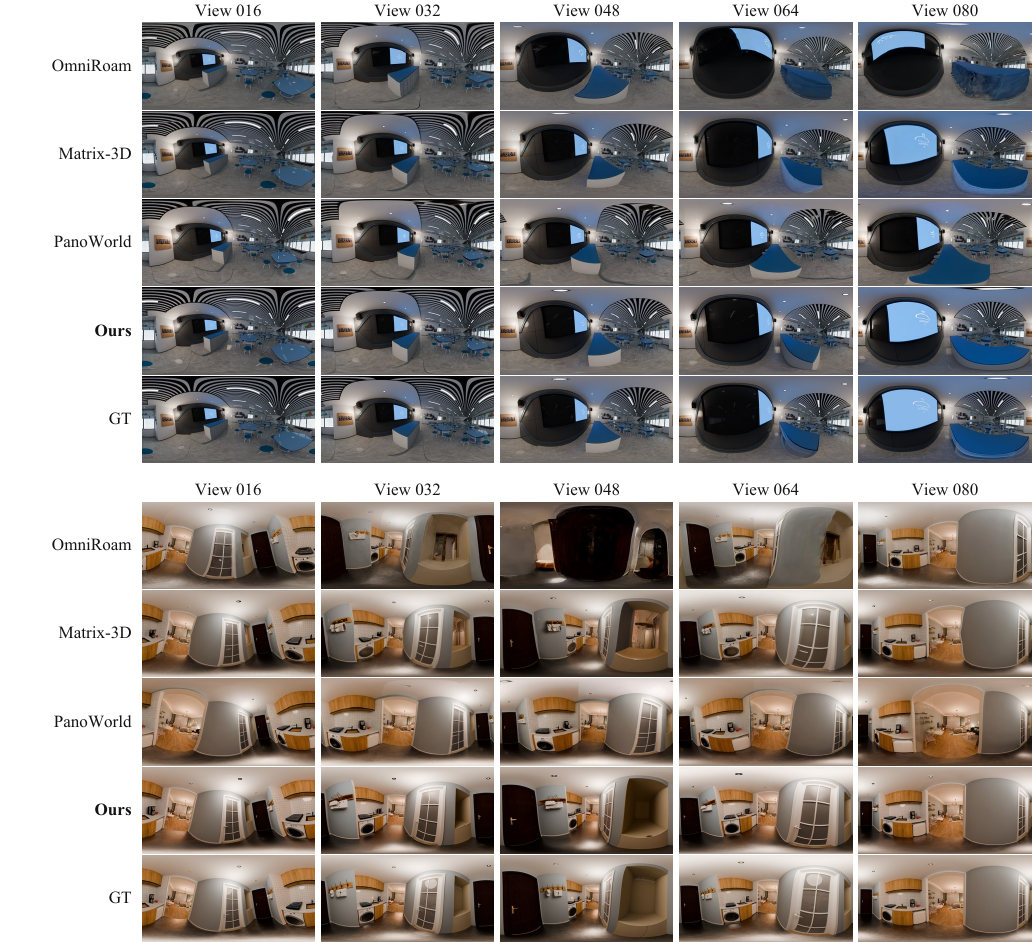}
\caption{\textbf{Qualitative results for Table~\ref{tab:supp_video_comparison}.}
Each block shows five panoramic views along a trajectory. Each column compares the methods and ground truth (GT) at the same camera pose.}
\label{fig:supp_panoramic_video_cases}
\end{figure*}